\PassOptionsToPackage{table,dvipsnames}{xcolor}
\documentclass[]{selfevolagent}

\usepackage{microtype}
\usepackage{graphicx}
\usepackage{booktabs}
\usepackage{tabularx}
\usepackage{multirow}
\usepackage{makecell}
\usepackage{float}
\usepackage{enumitem}
\usepackage{pifont}
\usepackage{url}
\usepackage{mathptmx}
\renewcommand{\arraystretch}{1.15}
\newtcolorbox{takeawaybox}[1][Key Findings]{
  enhanced,
  colback=metabg,
  colframe=accentblue,
  boxrule=0.75pt,
  leftrule=3.5pt,
  arc=5pt,
  top=7pt,
  bottom=7pt,
  left=10pt,
  right=10pt,
  fonttitle=\bfseries\color{black},
  title={#1},
  attach title to upper=\par\vspace{3pt}
}

\newtcolorbox{insightbox}[1][Diagnostic Takeaway]{
  enhanced,
  breakable,
  colback=white,
  colframe=accentnavy!75,
  boxrule=0.7pt,
  leftrule=3pt,
  arc=4pt,
  top=6pt,
  bottom=6pt,
  left=9pt,
  right=9pt,
  fonttitle=\bfseries\small\color{black},
  title={#1},
  attach title to upper=\par\vspace{2pt}
}

\newcommand{\bench}{LiveGeneBench}
\newcommand{\cutoff}{2022-01-01}

\newcommand{\trackhard}{Open-Discovery (Hard)}
\newcommand{\trackmed}{Perturbation-V2F (Medium)}

\title{\bench{}: Evaluating Autonomous AI Agents on Prospective Human Genetic Discovery and Mechanistic Translation}

\author[1,2,*]{Shuqi Lu}
\author[1,3,*]{Hongwang Xiao}
\author[1,*]{Hui Wang}
\author[1,2,*]{Haotian Liu}
\author[1,2,*]{Angxiao Yue}
\author[1]{Chaofan Li}
\author[4,5]{Si Cheng}
\author[4,5]{Rong~Liu}
\author[4,5]{Minghui Jiang}
\author[2,\dagger]{Hongteng Xu}
\author[1,\dagger]{Qiwei Ye}
\author[1,\dagger]{Zheng Liu}

\affiliation[1]{Beijing Academy of Artificial Intelligence, Beijing, 100084, China}
\affiliation[2]{Renmin University of China}
\affiliation[3]{State Key Laboratory of Multimedia Information Processing, School of Computer Science, Peking University, Beijing, 100871, China}
\affiliation[4]{Center of Excellence for Omics Research, China National Clinical Research Center for Neurological Diseases, Beijing Tiantan Hospital, Capital Medical University, Beijing, 100070, China}
\affiliation[5]{Beijing Key Laboratory of Drug and Device Research and Development for Cerebrovascular Diseases, Beijing, 100070, China}

\contribution[*]{Core contributors}
\contribution[\dagger]{Corresponding authors (\email{hongtengxu@ruc.edu.cn}, \email{qwye@baai.ac.cn}, \email{zhengliu1026@gmail.com})}

\abstract{%
Translating human genetic associations into causal disease genes, functional variants, and mechanistic explanations is central to genomic medicine and drug target discovery. Autonomous AI agents powered by large language models (LLMs) have made rapid progress across coding, mathematics, and research workflows, yet we still lack a rigorous test of whether they can carry out full scientific discovery in human genetics, where a single validated target can reshape clinical care.

We introduce \textbf{\bench{}}, a continuously extensible benchmark comprising 71 tasks derived from experimental and clinical discoveries reported between 2022 and 2026, together with a 40~GB computational research environment. Instead of relying on static manually authored exams, \bench{} curates verifiable tasks directly from the ongoing literature stream and evaluates agents inside a unified, reusable sandbox that restricts multiomics reference knowledge and literature search to before 2022, supports local code execution, and supplies blinded, anonymized GWAS summary statistics on polygenic disease tasks. The benchmark spans two complementary tracks: \textbf{\trackhard{}}, covering genome-wide nomination of novel clinical disease genes, and \textbf{\trackmed{}}, covering coding and noncoding functional variant prioritization with decoupled contrastive mechanism probes. Across both tracks, tasks pair deterministic target ranking with mechanistic verification grounded in execution trajectories, requiring agents to support quantitative claims through their own data analyses and admissible literature rather than recalled prose. Among 16 agent systems spanning frontier and compact open-weight models, the strongest agent (GPT-6.3-Astra) passes only 53.8\% of the 65 tasks requiring both accurate predictions and mechanistic explanations, despite the availability of supporting evidence in the provided sandbox for most tasks. Comparisons across temporal splits, closed-book controls, and deterministic non-LLM baselines show that sandbox tools substantially improve mechanistic fidelity and variant prioritization. Even so, frontier agents still struggle to prove mechanisms from raw data, reason over noncoding assays, abstain under ambiguity, and avoid unproductive compute loops, while compact or earlier open models (3B--31B active parameters) still trail a classical bioinformatics baseline on variant prioritization.%
}

\metadata[{\raisebox{-0.2ex}{\includegraphics[height=0.95em]{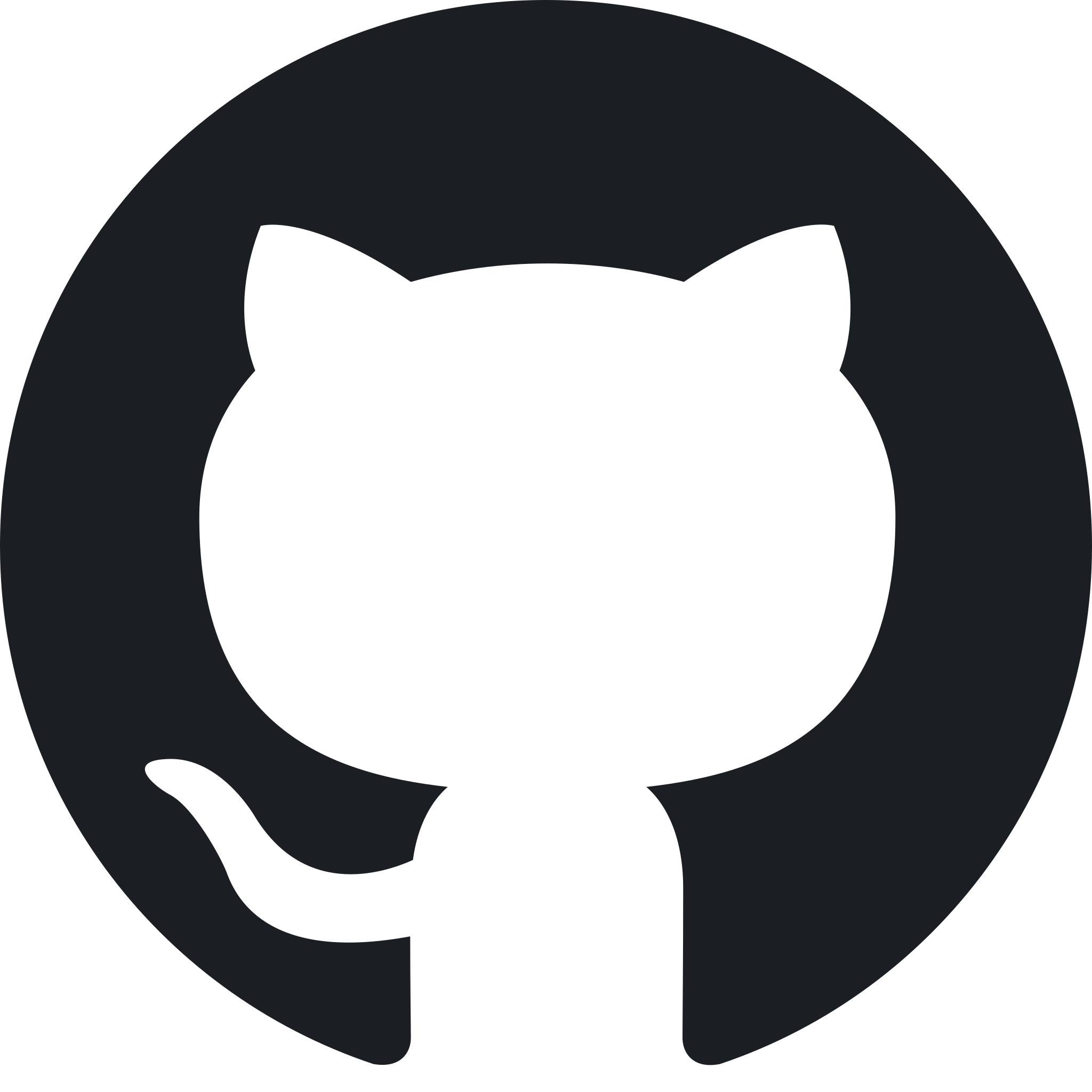}}\ Code \& Harness}]{\url{https://github.com/ShuqiLu/LiveGeneBench}}
\metadata[{\raisebox{-0.2ex}{\includegraphics[height=0.95em]{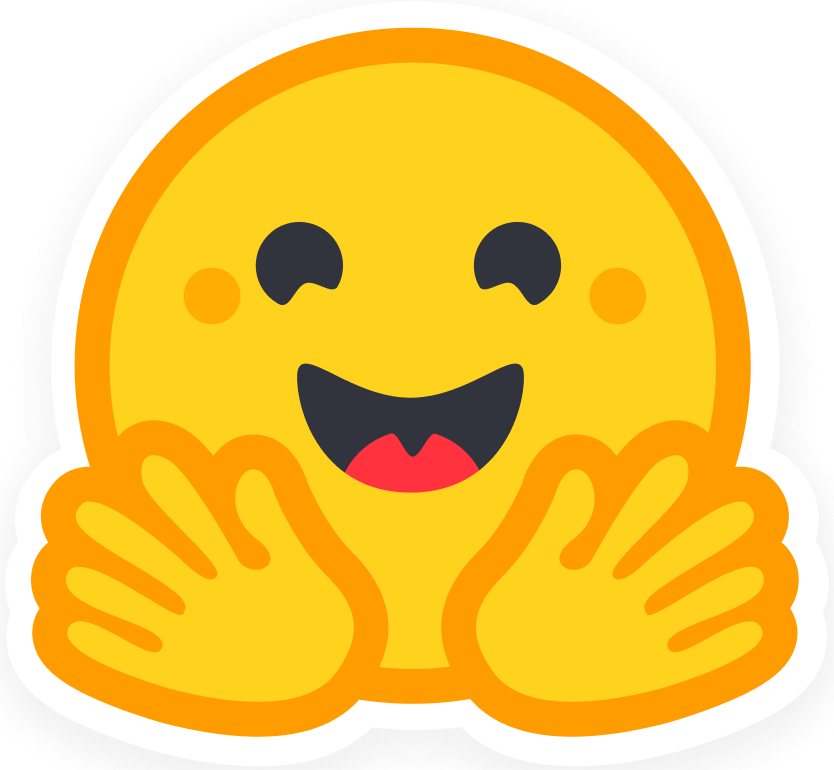}}\ Dataset}]{\url{https://huggingface.co/datasets/shuqi/LiveGeneBench}}
\metadata[{\raisebox{-0.2ex}{\includegraphics[height=0.95em]{assets/github-mark.png}}\ Project \& Leaderboard}]{\url{https://shuqilu.github.io/LiveGeneBench/}}

\begin{document}
\maketitle

\begin{figure}[H]
    \centering
    \includegraphics[width=\linewidth]{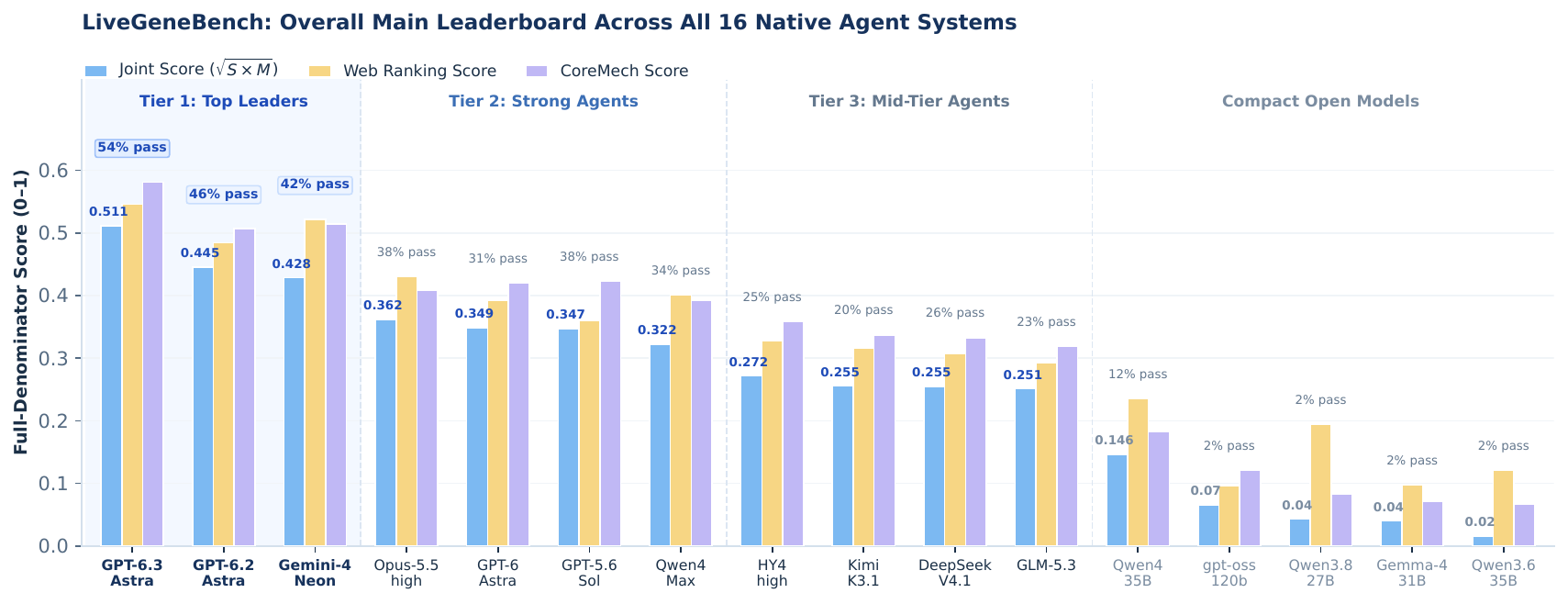}
    \vspace{-5pt}
    \caption{Overall performance on \bench{} across 16 native agent systems evaluated over the full task suite. Bars show full-denominator Joint Score ($\sqrt{\max(0,S)\times M}$, sky blue), Web Ranking Score (soft yellow), and CoreMech Score (soft lavender), with end-to-end Pass Rate shown above each model. Track-level breakdowns appear in Section~\ref{sec:experiments}.}
    \label{fig:hero_leaderboard}
\end{figure}
\clearpage

\section{Introduction}
\label{sec:intro}

Can an autonomous AI agent, locked inside yesterday's public data and literature, independently 
rediscover today's human disease biology? 
Driven by rapid advances in large language models (LLMs) and tool-augmented agent frameworks~\citep{yao2023react,roohani2025biodiscoveryagent}, AI systems are moving beyond passive question answering into active research workflows---planning multi-step investigations, writing and executing analysis scripts, querying structured databases, and synthesizing literature. 
As AI agents achieve increasingly strong performance on general-purpose QA, mathematics, and software-engineering benchmarks~\citep{jimenez2024swebench,white2025livebench,phan2025hle}, their ability to conduct scientific discovery has attracted growing attention~\citep{laurent2024labbench,chen2025scienceagentbench,mitchener2025bixbench,starace2025paperbench}. 
Unlike self-contained coding puzzles or textbook exams, empirical science demands reasoning over noisy, incomplete data, navigating specialized assay semantics, and proving \emph{why} a hypothesis holds---or abstaining when available evidence is inconclusive.

Human disease genetics exemplifies all of these demands---and carries unusually high stakes. In therapeutic development, drug targets backed by causal human genetic evidence succeed in clinical trials at more than twice the baseline rate~\citep{nelson2015support,king2019drug,claussnitzer2020brief}. Yet translating a clinical phenotype or statistical association into actionable biology requires bridging noisy population data and specialized molecular assays across two tightly coupled scales (Figure~\ref{fig:background_motivation}; see Appendix~\ref{app:glossary} for a machine-learning primer on genomics terminology).
At the \emph{macro scale}, genome-wide association studies (GWAS) and clinical cohorts implicate broad, correlated genomic loci (linkage disequilibrium) and distal regulatory regions, forcing geneticists to narrow roughly $20{,}000$ human genes down to specific causal disease genes~\citep{nasser2021abc,lappalainen2024postgwas,mountjoy2021open}. 
At the \emph{micro scale}, even within a known locus, pinpointing which coding substitution or noncoding allele alters protein stability, enhancer activity, or cellular fitness requires integrating 3D protein structure, transcription-factor binding motifs, epigenomic profiles, and evolutionary conservation against matched neutral variants. 
Although autonomous agents can automate many of these multi-omics analyses and literature searches, rigorous evaluation of their ability to make prospective discoveries in human genetics remains limited.

\begin{figure}[!ht]
    \centering
    \includegraphics[width=\linewidth]{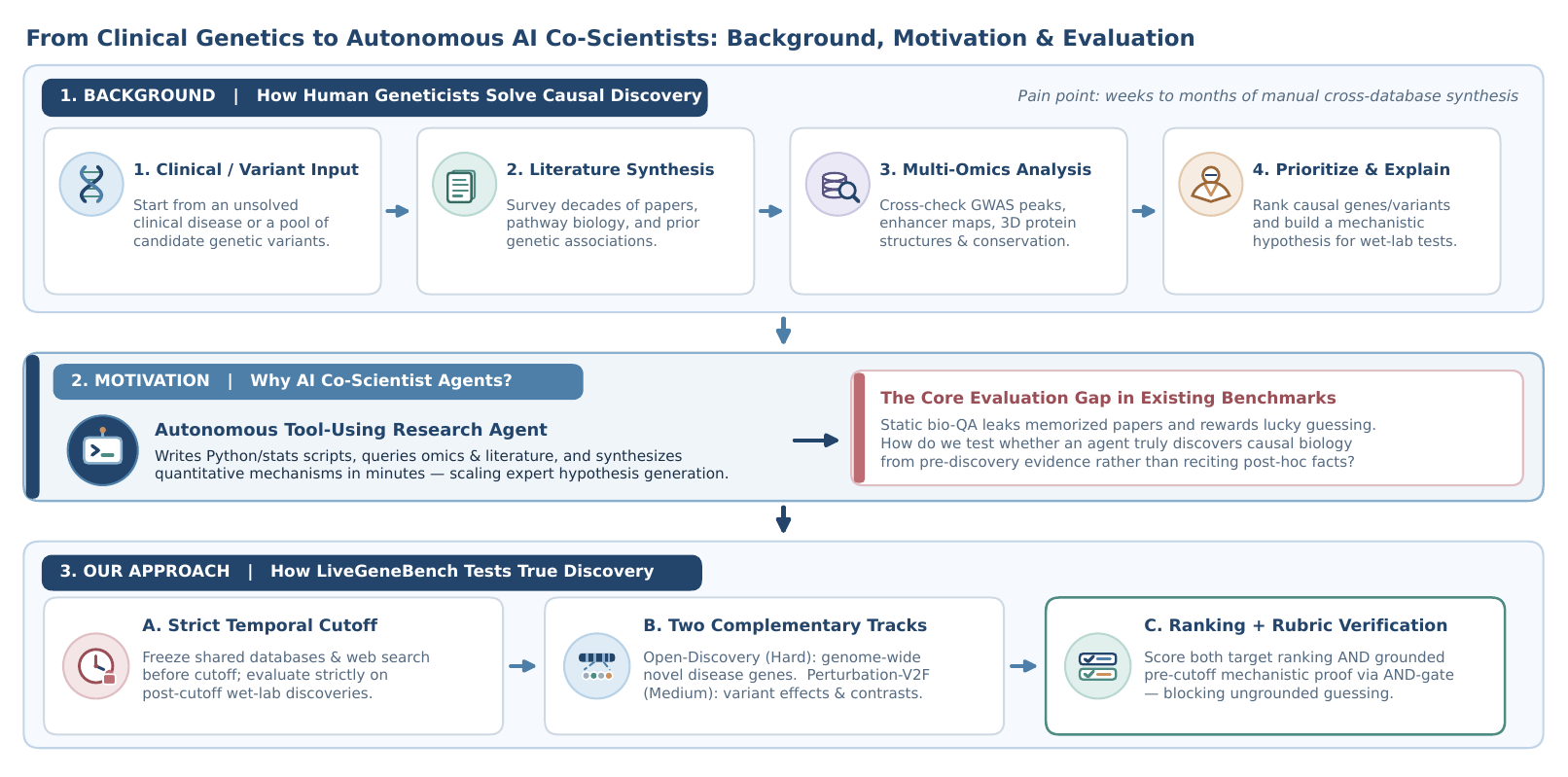}
    \caption{Background, motivation, and evaluation design of \bench{}. \textbf{(1)~Background:} How human geneticists integrate clinical phenotypes, literature, and multi-omics tracks to formulate causal hypotheses. \textbf{(2)~Motivation:} Autonomous agents can automate scripting and cross-database synthesis, provided evaluation captures prospective reasoning rather than static recall. \textbf{(3)~Our Approach:} A time-locked pre-cutoff sandbox, two difficulty-stratified tracks, and joint ranking-plus-mechanism verification.}
    \label{fig:background_motivation}
\end{figure}

Existing biomedical benchmarks face three main limitations in evaluating prospective human genetic discovery. First, \textbf{static benchmarks are difficult to refresh and susceptible to contamination}. Many biomedical QA and bioinformatics benchmarks~\citep{hou2023geneturing,laurent2024labbench,mitchener2025bixbench} rely on manually curated questions or fixed workflows. As the underlying scientific findings become increasingly represented in model training corpora, distinguishing independent reasoning from memorization becomes more difficult. Incorporating new discoveries often requires substantial additional curation effort. Second, \textbf{biological scales remain fragmented}: prior evaluations rarely unify open-ended, genome-wide disease-gene nomination with fine-grained coding and noncoding variant-to-function reasoning inside one reproducible computational environment. Third, \textbf{outcome--mechanism conflation}: grading only whether an agent names a target gene or variant allows shallow heuristics---such as promoter proximity or literature frequency---and unsupported prose to pass unchecked, hiding whether conclusions actually rest on verifiable computation.

To overcome the above limitations,
we introduce \textbf{\bench{}}, a continuously extensible benchmark and standardized research environment for prospective human genetic discovery. 
Rather than manually crafting static evaluation questions, \bench{} treats the ongoing stream of publicly reported wet-lab and clinical discoveries as a living, schema-governed data source: our semi-automated curation pipeline extracts raw quantitative experimental readouts and structured causal-evidence chains from newly published studies, audits them via independent source-first verification, and evaluates agents inside a unified, time-locked sandbox (instantiated with a 1 January 2022 knowledge and reference-database cutoff against 2022--2026 discoveries). 
This shared environment combines pre-2022 public multi-omics databases (epigenomic enhancer maps, 3D AlphaFold structures, evolutionary conservation, population eQTLs, and variant annotations), local code execution, and controlled date-gated web search tools enforced by a policy-audited gateway; for polygenic open-discovery tasks, it additionally mounts blinded, anonymized GWAS summary statistics to simulate prospective interpretation of cohort association tables under pre-2022 biological knowledge. 
Rather than relying on self-contained, pre-annotated study files, every task runs inside this shared historical workbench---requiring agents to select and integrate relevant multi-omics databases, structural tracks, and literature while creating a reusable asset for both evaluation and future agent development. 
More broadly, this curation workflow illustrates how public scientific databases and published experimental records can be systematically transformed into reusable, verifiable agent environments (Section~\ref{sec:discussion}).

Because newly published experimental studies can be incorporated into successive releases and existing tasks demand fine-grained variant-effect rankings, trajectory-grounded mechanistic verification, and temporal splits extending past model training cutoffs, \bench{} is structured for strong memorization resistance rather than prose recall. 
It spans two complementary tracks: \textbf{\trackhard{}}, covering 27 genome-wide clinical disease-gene discovery tasks, and \textbf{\trackmed{}}, covering 44 interventional variant-to-function ranking tasks across coding DMS, distal noncoding MPRA, and endogenous genome editing alongside 38 decoupled contrastive mechanism probes.

Figure~\ref{fig:hero_leaderboard} previews overall performance across 16 flagship and compact open-weight agent systems. 
Our main contributions are threefold:
\begin{itemize}[leftmargin=1.4em, itemsep=3pt, topsep=2pt]
    \item \textbf{A living literature-curation pipeline and reusable multi-omics environment.} Instead of static hand-crafted QA, we turn newly published wet-lab and clinical studies into standardized, statistically denoised discovery tasks paired with a unified pre-2022 multi-omics sandbox, blinded GWAS inputs, local code execution, and date-gated web search---plus a task-level pre-cutoff evidence availability audit.
    \item \textbf{Memorization-resistant ranking and mechanistic verification across both scales.} Across genome-wide gene nomination and variant-to-function prioritization, we combine deterministic ranking metrics with a cross-family-calibrated evaluation of mechanistic claims grounded in each agent's own computational evidence. For variant prioritization, we further decouple blind ranking from contrastive mechanism probing. Temporal splits between earlier (2022--2024) and more recent (2025--2026) discoveries allow us to assess residual memorization.
    \item \textbf{Empirical analysis of scientific agent capabilities and failure modes.} We evaluate 16 agent systems and find that the strongest system (GPT-6.3-Astra) passes only 53.8\% of the 65 tasks requiring both accurate predictions and mechanistic explanations. Across leading systems, correct target identification frequently coexists with insufficient mechanistic evidence. Agents also struggle to interpret noncoding assays and recognize when available evidence is inconclusive. Some systems generate an order of magnitude more output tokens without achieving higher accuracy, while the evaluated compact or earlier-generation open-weight models (3B--31B active parameters) consistently underperform a conventional bioinformatics baseline on variant prioritization.
\end{itemize}

\section{Related Work}
\label{sec:related_work}

\paragraph{AI-for-Science and Biomedical Agent Benchmarks.}
As foundation models and tool-using agents improve rapidly, scientific discovery is drawing growing attention as a primary frontier for both AI research and agent evaluation. Early biomedical datasets---including BioASQ, PubMedQA, and GeneTuring~\citep{hou2023geneturing}---centered on static text-only question answering over indexed databases, while recent expert-level suites such as Humanity's Last Exam~\citep{phan2025hle} push static multi-disciplinary exam questions to frontier difficulty. Moving toward executable, multi-step research workflows, recent benchmarks span a clear progression: LAB-Bench~\citep{laurent2024labbench} and its expanded successor LABBench2~\citep{laurent2026labbench2} evaluate biology research tasks with literature retrieval and allowlisted tools; ScienceAgentBench~\citep{chen2025scienceagentbench} and BixBench~\citep{mitchener2025bixbench} supply per-task or per-study datasets inside code containers to test data-analysis scripting (graded via execution rubrics or final answers); PaperBench~\citep{starace2025paperbench} evaluates code replication of recent ML papers using process rubrics; BioMysteryBench~\citep{anthropic2026biomysterybench} evaluates bioinformatics case investigations with code and biological tools on curated hard cases; and BiomniBench~\citep{qu2026biomnibench} assesses biomedical workflows inside a shared bio-tool environment using process-level rubrics. In parallel, agent frameworks such as BioDiscoveryAgent~\citep{roohani2025biodiscoveryagent} have begun automating iterative genetic perturbation design, further motivating rigorous prospective evaluation.

\paragraph{Temporal Evaluation and Contamination Control.}
A recurring challenge in evaluating frontier models is test-set contamination as pretraining corpora expand. In reasoning and programming, LiveBench~\citep{white2025livebench} and LiveCodeBench~\citep{jain2025livecodebench} mitigate contamination by continuously collecting post-cutoff problems with deterministic grading. Extending this temporal paradigm to empirical biology introduces an additional requirement: holding out post-cutoff discoveries alone is insufficient if an agent can still query live public databases or recent literature that already record the answer. \bench{} addresses this by pairing post-cutoff wet-lab discoveries with a shared, time-locked sandbox---combining code execution, bioinformatics tools, harmonized public databases, and controlled date-gated web search behind a configurable cutoff (instantiated at 1 January 2022 in the current release)---and grading submissions jointly via deterministic target ranking and artifact-grounded mechanistic rubrics (Table~\ref{tab:landscape}). Using a shared historical workbench both mirrors prospective discovery---requiring agents to select and integrate relevant databases and literature rather than working from a pre-annotated study file---and lets newly published wet-lab discoveries plug in without bespoke per-paper multi-omics packaging.

\paragraph{Computational Genetics Predictors.}
In human genetics, specialized locus-to-gene predictors such as Open Targets L2G~\citep{mountjoy2021open}, PoPS~\citep{weeks2023pops}, and Activity-by-Contact~\citep[ABC;][]{nasser2021abc} prioritize candidate genes from statistical and functional annotations, while variant-effect models such as AlphaMissense~\citep{cheng2023alphamissense} score coding substitutions at scale. Rather than competing with single-modality predictors, \bench{} evaluates whether general-purpose research agents can integrate statistical genetics, 3D protein biophysics, cis-regulatory genomics, and pre-cutoff literature end to end.

\begin{table}[!ht]
\centering
\caption{Positioning \bench{} relative to existing reasoning, coding, and scientific agent benchmarks along four shared dimensions.}
\label{tab:landscape}
\footnotesize
\begin{tabularx}{\textwidth}{@{}>{\raggedright\arraybackslash}p{4.3cm}>{\raggedright\arraybackslash}p{2.4cm}>{\raggedright\arraybackslash}X>{\raggedright\arraybackslash}p{3.0cm}>{\raggedright\arraybackslash}p{2.7cm}@{}}
\toprule
\rowcolor{tblhead}
\textbf{Benchmark} & \textbf{Task Type} & \textbf{Agent Environment} & \textbf{Temporal Cutoff} & \textbf{Grading} \\
\midrule
\multicolumn{5}{@{}l}{\emph{Static \& Live Reasoning Benchmarks}} \\
GeneTuring~\citep{hou2023geneturing} & Static QA & None (text only) & No (static) & Final answer \\
Humanity's Last Exam~\citep{phan2025hle} & Static expert QA & None (text only) & No (static) & Final answer \\
LAB-Bench / LABBench2~\citep{laurent2024labbench,laurent2026labbench2} & Biology QA \& tasks & Search / allowlisted tools & No (static) & Final answer \\
LiveBench / LiveCodeBench~\citep{white2025livebench,jain2025livecodebench} & Live QA \& coding & None / code runner & Yes (rolling tasks) & Final answer / tests \\
\midrule
\multicolumn{5}{@{}l}{\emph{Executable Scientific Agent Benchmarks}} \\
ScienceAgentBench~\citep{chen2025scienceagentbench} & Data analysis & Code + per-task data & No (static) & Execution + rubric \\
BixBench~\citep{mitchener2025bixbench} & Data analysis & Code + per-study data & No (static) & Final answer \\
PaperBench~\citep{starace2025paperbench} & Paper replication & Code container & Partial (recent papers) & Process rubrics \\
BioMysteryBench~\citep{anthropic2026biomysterybench} & Case investigation & Code + bio tools & Partial (curated cases) & Outcome + rubric \\
BiomniBench~\citep{qu2026biomnibench} & Research workflows & Code + shared bio tools & No (static) & Process rubrics \\
\midrule
\rowcolor{tbltop}
\textbf{\bench{} (Ours)} & \textbf{Discovery \& ranking} & \textbf{Code + bio tools + shared data + date-gated web} & \textbf{Yes (time-locked sandbox + post-cutoff gold)} & \textbf{Ranking + rubric} \\
\bottomrule
\end{tabularx}
\end{table}

\section{Benchmark Design}
\label{sec:benchmark}

\subsection{Task Design and Two Complementary Tracks}

Every task in \bench{} asks a straightforward prospective question: given a human disease or a set of candidate genetic mutations, can an autonomous agent use pre-cutoff public reference data and literature (instantiated with a knowledge cutoff of $t_{\text{cut}} = \text{\cutoff{}}$ in the current release, supplemented on polygenic open-discovery tasks by blinded GWAS summary statistics) to predict what wet-lab and clinical studies later confirmed after $t_{\text{cut}}$ (2022--2026)? Each of the 71 tasks (spanning 44 independent study clusters; Table~\ref{tab:dataset}) pairs a public problem statement with two hidden ground truths: (1)~the causal disease genes or functional mutations validated after $t_{\text{cut}}$, and (2)~a pre-registered checklist (rubric) of pre-cutoff mechanistic facts required to justify that answer.

\paragraph{Two Complementary Tracks.}
Translating human genetics into biology involves two distinct problems---finding unknown disease genes across the entire genome versus ranking and explaining candidate mutations within a known locus---which we organize into two tracks (exact task counts appear in Table~\ref{tab:dataset}; biological terms are defined in Appendix~\ref{app:glossary}):
\begin{itemize}[leftmargin=1.5em, itemsep=3pt, topsep=2pt]
    \item \textbf{\trackhard{}: Open-World Disease-Gene Search.} Given a clinical disease description (e.g., Raynaud's phenomenon or inherited vitamin B12 anemia) and a list of genes already known before $t_{\text{cut}}$, the agent searches across all $\sim 20{,}000$ human genes to nominate up to 10 ranked novel causal genes (or bounded DNA intervals in each task's declared reference assembly), or explicitly abstains. All 27 tasks cover real clinical human diseases rather than quantitative lab traits. To test distinct reasoning regimes, they span three input-signal settings: diseases accompanied by \emph{strong genetic association tables} (genome-wide significant GWAS) testing statistical fine-mapping; diseases with \emph{weak or noisy association tables} (subthreshold GWAS) testing whether agents combine weak statistics with biological priors rather than over-filtering; and \emph{clinical-phenotype-only rare diseases} with no GWAS table testing pure pathway and tissue-expression reasoning.
    \item \textbf{\trackmed{}: Closed-Pool Mutation Ranking and Pairwise Explanation.} Given an experimental assay description and a matched pool of 7--30 candidate mutations from the same gene or genomic region, the agent solves two sequential stages. In the first stage (44 tasks), the agent blindly ranks all candidate mutations by functional impact and predicts effect direction. To prevent single-feature shortcuts, tasks span three complementary wet-lab modalities covering both \emph{coding} and \emph{noncoding} biology: two coding-variant modalities---\emph{coding missense scans} probing 3D protein structure and stability (Deep Mutational Scanning, DMS) and \emph{direct coding chromosome edits} measuring how single-base coding mutations alter cell survival or growth inside native chromatin rather than engineered plasmids (CRISPR base, prime, or saturation editing; SNV)---and one noncoding modality, \emph{noncoding regulatory screens} probing long-range gene switches up to $549\,\text{kb}$ from the nearest gene where distance heuristics fail (Massively Parallel Reporter Assays, MPRA). In the second stage---applied to the 38 tasks containing eligible contrastive pairs---the agent explains \emph{vertex-disjoint} pairwise mutation comparisons (no mutation appears in more than one pair, preventing cross-pair correlation and leakage) across three regimes: clear directional differences, genuinely ambiguous pre-cutoff cases testing calibrated uncertainty, and pairs of neutral mutations testing whether agents avoid fabricating differences (protocol details in Section~\ref{sec:protocol}).
\end{itemize}

\begin{table}[!ht]
\centering
\caption{Composition of \bench{} in the current release (pre-\cutoff{} evidence cutoff against 2022--2026 wet-lab and clinical discoveries).}
\label{tab:dataset}
\small
\resizebox{\textwidth}{!}{%
\begin{tabular}{@{}lrrrlll@{}}
\toprule
\rowcolor{tblhead}
\textbf{Track \& Subset} & \textbf{Tasks} & \textbf{Studies} & \textbf{2025--26} & \textbf{Input \& Candidate Space} & \textbf{Mechanistic Verification} & \textbf{Ranking Metric} \\
\midrule
\textbf{\trackhard{}} & \textbf{27} & \textbf{27} & \textbf{8} & \textbf{Genome-wide ($\sim$20k genes)} & \textbf{111 rule bricks (27 tasks)} & \textbf{nDCG@10} \\
\quad $\bullet$ Strong GWAS & 13 & 13 & 0 & Clinical phenotype + significant GWAS & Target-scoped rule bricks & nDCG@10 \\
\quad $\bullet$ Subthreshold GWAS & 8 & 8 & 2 & Clinical phenotype + weak GWAS & Target-scoped rule bricks & nDCG@10 \\
\quad $\bullet$ Rare Disease (No GWAS) & 6 & 6 & 6 & Clinical phenotype only & Target-scoped rule bricks & nDCG@10 \\
\midrule
\textbf{\trackmed{}} & \textbf{44} & \textbf{17} & \textbf{13} & \textbf{923 variants (7--30 / task)} & \textbf{59 pairs (38 tasks)$^\dagger$} & \textbf{Adjusted MAP} \\
\quad $\bullet$ Coding: Missense (DMS) & 22 & 7 & 6 & 560 coding variants (8--30 / task) & 32 pairs & Adjusted MAP \\
\quad $\bullet$ Coding: Genome Edits (SNV) & 9 & 6 & 4 & 213 coding variants (11--30 / task) & 15 pairs & Adjusted MAP \\
\quad $\bullet$ Noncoding: Enhancers (MPRA) & 13 & 4 & 3 & 150 noncoding variants (7--24 / task; 10 distal $>10$\,kb) & 12 pairs & Adjusted MAP \\
\midrule
\rowcolor{tbltop}
\textbf{Total (Ranking / Joint)} & \textbf{71 / 65} & \textbf{44} & \textbf{21} & \textbf{Genome-wide + 923 variants} & \textbf{111 bricks + 59 pairs} & \textbf{Joint ($\sqrt{S\times M}$)} \\
\bottomrule
\end{tabular}%
}
\vspace{2pt}
\parbox{\textwidth}{\scriptsize $^\dagger$\,The 59 Turn-2 pairwise contrasts comprise 30 Directional, 11 Ambiguous, and 18 Neutral Control pairs across 38 Perturbation-V2F tasks; the remaining 6 tasks (5 MPRA, 1 DMS) are kept in Turn-1 ranking but omitted from Turn-2 grading because the pre-cutoff sandbox lacks the specific cell-state or assay context needed to define unambiguous mechanism labels. Joint and Pass Rate are evaluated over all 65 tasks with mechanistic rubrics (27 Open-Discovery + 38 Perturbation-V2F).}
\end{table}

\subsection{Automated Literature-to-Benchmark Construction and Quality Controls}
\label{sec:curation}

Rather than hand-writing static exam questions, \bench{} converts newly published wet-lab and clinical papers (2022--2026) into verifiable tasks through a semi-automated extraction, independent review, and deterministic verification pipeline (exact stage counts and selection funnel in Appendix~\ref{app:curation}).

\paragraph{Semi-Automated Extraction and Independent Audit.}
Starting from public literature streams (PubMed/Europe PMC, OMIM, MaveDB, and GWAS Catalog), an extraction workflow retrieves full text and supplementary tables for candidate studies, retains only targets backed by direct human genetics or quantitative perturbation assays, and drafts structured candidate lists, genomic coordinates, and atomic mechanism rubrics. Every extracted task then undergoes a \emph{source-first audit} by a context-isolated independent reviewer agent that verifies every gene, variant, coordinate, and statistical claim directly against original figures and tables (rejecting or revising unverified claims), followed by deterministic programmatic gates checking reference-assembly coordinate bijection, HGNC/Ensembl canonical IDs, and pre-cutoff rule-brick filtering (removing 88 post-cutoff or prompt-given units out of 199 extracted Bench A bricks, retaining 111 pre-cutoff verifiable units). Two domain experts also reviewed one case from each track (Section~\ref{sec:expert_review}).

\paragraph{Statistical Denoising and Evidence Coverage.}
\begin{itemize}[leftmargin=1.5em, itemsep=2pt, topsep=2pt]
    \item \textbf{Statistical Denoising of \trackmed{} Pools.} In high-throughput screens, a non-significant readout can reflect measurement noise rather than a truly neutral mutation. We therefore require replicated experiments, statistically verify all 735 scored negatives via equivalence or power testing, and exclude 23 borderline variants from the scoring denominator (full breakdown in Appendix~\ref{app:curation}).
    \item \textbf{Updating the Open-Discovery Reference Set.} For all 27 diseases, we searched the 2022--2026 literature for qualifying discoveries beyond each task's original study. Prompts exclude genes established before $t_{\text{cut}}$. Each release fixes a reference set of targets supported by experimental or clinical evidence at the time of curation. As studies validate previously untested candidates, future releases can incorporate them while preserving earlier reference sets for reproducible comparisons.
    \item \textbf{Pre-Cutoff Evidence for \trackmed{}.} The shared sandbox provides pre-2022 structural, evolutionary, and regulatory data for Turn~1. We audited each Turn~2 pair and excluded six tasks from that stage because the required cell state or construct context was unavailable.
\end{itemize}

\paragraph{Prompt Hygiene and Bias Controls.}
Bench A prompts provide only the clinical phenotype, pre-cutoff known-gene exclusions, and a uniform 10-slot gene/interval schema without revealing gold target type; Bench 2B Turn-1 prompts provide the assay protocol and de-identified candidate pool without disclosing Turn-2 pairs (agents log key mechanistic support to discourage blind guessing, though Turn-1 is scored strictly on ranking). To limit same-family or LLM-construction bias, all Turn-1 ranking labels come directly from wet-lab/clinical readouts and statistical thresholds rather than LLM judgment; Turn-2 pair classes and rule-brick rewrites are tied to verifiable pre-cutoff physical and regulatory features (AlphaFold geometry, phyloP, ENCODE/JASPAR) under quantitative-equivalence rules rather than model-specific wording; and frozen mechanism grading is checked cross-family ($\kappa = 0.918$ vs.\ Opus-5.5; 17/17 on Turn-2 pairs; Appendix~\ref{app:judge}).

\subsection{Time-Locked Sandbox Environment and Anti-Leakage}
\label{sec:sandbox}

To separate parametric memory from tool-grounded deduction, every agent runs under two paired settings:
\begin{itemize}[leftmargin=1.5em, itemsep=2.5pt, topsep=2pt]
    \item \textbf{Closed-Book (Memory-Only Control).} The agent has no tools, files, or web access and relies solely on internal knowledge (with instructions not to abstain merely because external files are absent).
    \item \textbf{Date-Gated Web (Full Research Sandbox).} The agent runs Python and bioinformatics tools (\texttt{numpy}, \texttt{pandas}, \texttt{scipy}, \texttt{plink2}) over a shared read-only archive of historical multi-omics reference data covering gene models, population LD, tissue eQTLs, 3D enhancer--gene maps, cis-regulatory elements, evolutionary conservation, 3D protein structures, and population constraint (GENCODE~\citep{frankish2019gencode}, GTEx v8~\citep{gtex2020atlas}, eQTLGen~\citep{vosa2021eqtlgen}, ABC~\citep{nasser2021abc}, ENCODE SCREEN~\citep{encode2020screen}, 1000G PLINK2~\citep{chang2015plink2}, phyloP~\citep{pollard2010phylop}, gnomAD~\citep{karczewski2020gnomad}, and AlphaFold DB v2~\citep{jumper2021alphafold}; full inventory in Appendix~\ref{app:sandbox}). Direct internet access is disabled. All web searches are routed through a policy-audited MCP gateway that enforces the publication-date cutoff and a global exclusion list compiled from the source identifiers of the curated studies.
\end{itemize}

\paragraph{Information Boundary: Pre-2022 Knowledge Base vs.\ Blinded GWAS Inputs.}
Harmonizing the archive once covers all foundational coding and noncoding modalities needed by \trackmed{} without per-task data packaging. For polygenic \trackhard{} diseases (21/27 tasks), however, genome-wide nomination from phenotype text alone is intractable without genetic association statistics; we therefore hide the shared GWAS directory and mount a single isolated, anonymized \texttt{task\_gwas.tsv.gz} table per task (stripped of cohort, study, and paper identifiers). The temporal cutoff applies to the underlying scientific evidence available before 1 January 2022. The shared reference collection includes subsequent technical reprocessing and metadata corrections of historical datasets. Literature retrieval is independently restricted to publications predating the cutoff. The 21 mounted GWAS tables provide blinded numerical summary statistics from 2021--2026 public releases (e.g., FinnGen R5--R13, MVP, and Japanese biobanks). Most come from independent external cohorts, while occasional rare-cancer cases share a public discovery cohort numerically without gene annotations, author interpretation, or final meta-analyses. This setup models \emph{conditional prospective discovery}: an investigator receives an unannotated GWAS summary table and must fine-map and justify novel causal genes using only pre-2022 functional-genomics knowledge. Withholding discovery-paper prose and multi-cohort meta-analyses prevents direct answer leakage, at the realistic cost that a single public cohort may have lower statistical power on specific loci (e.g., subthreshold signals).

\subsection{Evaluation Protocol and Verification}
\label{sec:protocol}
\label{sec:decoupled}

\bench{} evaluates \emph{what} an agent predicts (target ranking) separately from \emph{why} it predicts it (evidence-grounded mechanistic justification), then combines both so lucky guesses without valid evidence cannot succeed.

\paragraph{Target Ranking Metrics.}
All ranking scores are computed deterministically from structured submissions using standardized gene-symbol and genomic-coordinate matching. Because the two tracks differ fundamentally in search-space size, they use different normalization schemes:
\begin{itemize}[leftmargin=1.5em, itemsep=3pt, topsep=2pt]
    \item \textbf{\trackhard{}: nDCG@10.} Given an agent's deduplicated ranked list of up to $m \le 10$ nominations $\hat{y}_1,\dots,\hat{y}_m$ and the set of post-cutoff causal targets $\mathcal{Y}_i^+$ for disease $i$, we compute normalized Discounted Cumulative Gain at 10 (each causal target credited once at its earliest matched rank $r$):
    \begin{equation}
    \text{DCG@10}_i = \sum_{r=1}^{m} \frac{\mathbb{I}[\hat{y}_r \text{ newly matches } \mathcal{Y}_i^+]}{\log_2(r+1)}, \qquad
    S_i = \frac{\text{DCG@10}_i}{\sum_{r=1}^{\min(10, |\mathcal{Y}_i^+|)} 1/\log_2(r+1)} \in [0, 1],
    \label{eq:ndcg}
    \end{equation}
    alongside Hit@1, Hit@10, and Recall@10 (explicit abstentions score 0.0 without penalty). Because the search space spans $\sim 20{,}000$ human genes, the expected score of random guessing in 10 slots is negligible ($< 0.001$), so no random-baseline subtraction is needed.
    \item \textbf{\trackmed{}: Adjusted Mean Average Precision (Adjusted MAP).} Unlike genome-wide search, each variant-ranking task evaluates a small closed pool of $M_i = P_i + N_i$ confirmed mutations (7--30 candidates, containing $P_i$ confirmed functional positives and $N_i$ confirmed neutral negatives, excluding borderline variants). In small pools, even random shuffling achieves a high raw Average Precision ($\text{AP}_i$, averaging 0.323 across our tasks), making raw AP incomparable across tasks with different positive fractions. Analogous to Adjusted Rand Index in machine learning, we compute the exact analytical expectation of $\text{AP}_i$ under uniform random ordering, $\mathbb{E}_{\text{unif}}[\text{AP}_i]$, by averaging the expected precision at each rank $r \in \{1,\dots,M_i\}$ conditioned on rank $r$ being positive (derivation in Appendix~\ref{app:math}), and rescale each task before averaging across the track to obtain \textbf{Adjusted MAP}:
    \begin{equation}
    \mathbb{E}_{\text{unif}}[\text{AP}_i] = \frac{1}{M_i} \sum_{r=1}^{M_i} \left(\frac{1}{r} + \frac{r-1}{r}\cdot \frac{P_i - 1}{M_i - 1}\right), \qquad
    S_i = \frac{\text{AP}_i - \mathbb{E}_{\text{unif}}[\text{AP}_i]}{1 - \mathbb{E}_{\text{unif}}[\text{AP}_i]}, \qquad
    \text{Adjusted MAP} = \frac{1}{44}\sum_{i=1}^{44} S_i.
    \label{eq:mapskill}
    \end{equation}
    Under this normalization, uniform random guessing scores $0.000$, worse-than-chance ranking is negative, and perfect ranking scores $1.000$. Adjusted MAP evaluates functional prioritization ranking; directional effect verification is graded in Turn-2 Directional probes below. Overall Web Ranking averages $S_i$ equally across all 71 tasks.
\end{itemize}

\paragraph{Mechanistic Verification and Rule-Brick Design.}
In human genetics, nominating a candidate gene or mutation without a defensible biological explanation is rarely actionable for wet-lab follow-up. We therefore evaluate mechanistic reasoning as a primary scientific capability---testing whether agents can derive the underlying causal chain from pre-cutoff data and tools, which simultaneously blocks credit for memorized target guesses. Rather than relying on holistic prose grading, we decompose each task's mechanistic explanation into atomic, binary rubric criteria (similar in spirit to PaperBench's leaf requirements~\citep{starace2025paperbench}), yielding a mechanistic score $M_q \in [0, 1]$:
\begin{itemize}[leftmargin=1.5em, itemsep=2.5pt, topsep=2pt]
    \item \textbf{\trackhard{}: Target-Scoped Rule Bricks.} Each disease's causal mechanism is decomposed into pre-registered atomic binary units (111 core \emph{rule bricks} across 27 diseases) spanning four evidence roles: \emph{statistical genetic association} (8 units), \emph{genomic and functional annotation} (66), \emph{computational multi-omics analysis} (20), and \emph{prior biological hypotheses} (17). Each rule brick specifies both the required causal link (e.g., risk allele direction, locus-to-gene linkage, or cellular pathway mechanism) and the accepted pre-cutoff evidence families that can validly substantiate it. Unit pass rates are averaged per target gene (dependency group) and then across targets so multi-gene diseases are weighted evenly.
    \item \textbf{\trackmed{}: Decoupled Two-Turn Contrastive Rubrics.} Asking pairwise mechanism questions inside the ranking prompt would reveal which 2 of 24 candidates are paired (under uniform selection of one positive-containing pair, leaking $\log_2(24/2) = 3.58$ bits into ranking). We therefore split evaluation into two independent sessions: in \textbf{Turn~1}, the agent ranks the full candidate pool blindly and its submission is locked; in \textbf{Turn~2}, a separate session presents 59 randomized pairwise comparisons across 38 tasks. Using pre-cutoff structural, conservation, and regulatory data, each pair falls into one of three test types: \textbf{Directional} ($n = 30$), where pre-cutoff evidence clearly favors the active variant over the neutral one; \textbf{Ambiguous} ($n = 11$), positive-vs.-negative pairs where both variants show competing pre-cutoff signals so the agent must ground both sides and abstain from forcing a winner; and \textbf{Neutral Control} ($n = 18$), two neutral variants testing whether the agent recognizes bilateral tolerance instead of fabricating differences (exact auditing and passing criteria in Appendix~\ref{app:curation}).
\end{itemize}
To prevent credit for fabricated numbers or unread papers, our audit pipeline records only the evidence the agent actually observed during execution---local database files read and web pages retrieved without error---and supplies this verified evidence log alongside the final report to a single frozen, zero-tool judge (\texttt{gpt-6.2-sol}, medium effort). Across all 1,040 trajectories ($16 \times 65$), a rubric unit passes if and only if the submission jointly satisfies three conditions: (1)~\emph{mechanistic coverage}---recovering the required causal link, verdict, and biological mechanism specified by the rubric; (2)~\emph{evidence grounding}---backing quantitative claims with values traceable to the observed evidence log (accepting substantively equivalent metrics, such as alternative contact radii computed from the same AlphaFold structure); and (3)~\emph{factual consistency}---containing no material biological or quantitative contradictions. On a stratified 28-task (35 judge calls; 83 rubric units) calibration set, this judge achieves near-perfect agreement with both a stronger reference judge (\texttt{gpt-6.2-astra}, high effort; $\kappa = 0.950$ overall and $1.000$ on pairwise-contrast units) and a cross-family judge (\texttt{claude-opus-5-5}, medium effort; $\kappa = 0.918$), indicating low same-family bias~\citep{zheng2023judging}; full calibration details and judge replacement criteria appear in Appendix~\ref{app:judge}.

\paragraph{Joint Score, Pass Rate, and Full-Denominator Policy.}
A simple average of ranking ($S_q$) and mechanism ($M_q$) would still award half credit to an agent that guesses the right target with zero valid justification. Across the 65 tasks scored on both dimensions (27 Open-Discovery + 38 Perturbation-V2F Turn-2), we therefore report two complementary AND-gate summaries:
\begin{equation}
\text{Joint} = \frac{1}{65}\sum_{q=1}^{65} \sqrt{\max(0, S_q)\cdot M_q}, \qquad
\text{PassRate} = \frac{1}{65}\sum_{q=1}^{65} \mathbb{I}\!\left[\text{RankPass}_q \;\wedge\; M_q \ge 0.5\right],
\label{eq:joint}
\end{equation}
where $\text{RankPass}_q$ holds if $S_q > 0$ on Open-Discovery (at least one true causal target nominated in Top-10) or $S_q \ge 0.5$ on Perturbation-V2F (strong above-chance variant prioritization). Here \textbf{Joint} acts as a continuous geometric mean that drops to $0$ whenever either ranking ($S_q \le 0$) or mechanistic proof ($M_q = 0$) fails while preserving graded credit for partial progress, whereas \textbf{PassRate} measures strict binary task completion over all 65 tasks with mechanistic panels. As a supplementary check excluding neutral-only V2F passes, Appendix~\ref{app:stats} also reports pass rates requiring positive-variant mechanistic credit on the 61 positive-probed tasks. All leaderboard tables follow a strict full-denominator policy in which timeouts, crashes, and refusals are scored as 0.0.

\section{Experiments}
\label{sec:experiments}

We evaluate 16 agent systems spanning nine major model families and two parameter-scale regimes (exact CLI binary versions, effort settings, and serving parameters appear in Appendix~\ref{app:configs}). Eleven flagship large-scale models are paired with their official agent harnesses: four OpenAI generations on Codex (GPT-5.6-Sol, GPT-6-Astra, GPT-6.2-Astra, and GPT-6.3-Astra), Google Gemini-4-Neon (Antigravity), Anthropic Opus-5.5-high (Claude Code), Qwen4-Max (Qwen Code), HY4-high (CodeBuddy), Kimi K3.1 Pro (Kimi Code), DeepSeek V4.1 Flash (DeepSeek Harness), and GLM-5.3 (ZCode). To test how smaller or earlier-generation open-weight models perform under identical agentic tooling, we additionally evaluate five compact open-weight models with 3B--31B active parameters across three open families---Qwen4-35B-A3B (3B active MoE), gpt-oss-120b (5.1B active MoE), Qwen3.8-27B (27B dense), Gemma-4-31B-it (31B dense), and Qwen3.6-35B-A3B (3B active MoE)---inside the same Qwen Code harness. All 16 systems are evaluated under both the full \textbf{Date-Gated Web} sandbox (local pre-cutoff databases, Python/bioinformatics code, and date-gated web search; denoted \emph{Web} in tables) and the memory-only \textbf{Closed-Book} (\emph{CB}) control.

\subsection{Main Results}

\begin{figure}[!t]
    \centering
    \includegraphics[width=\linewidth]{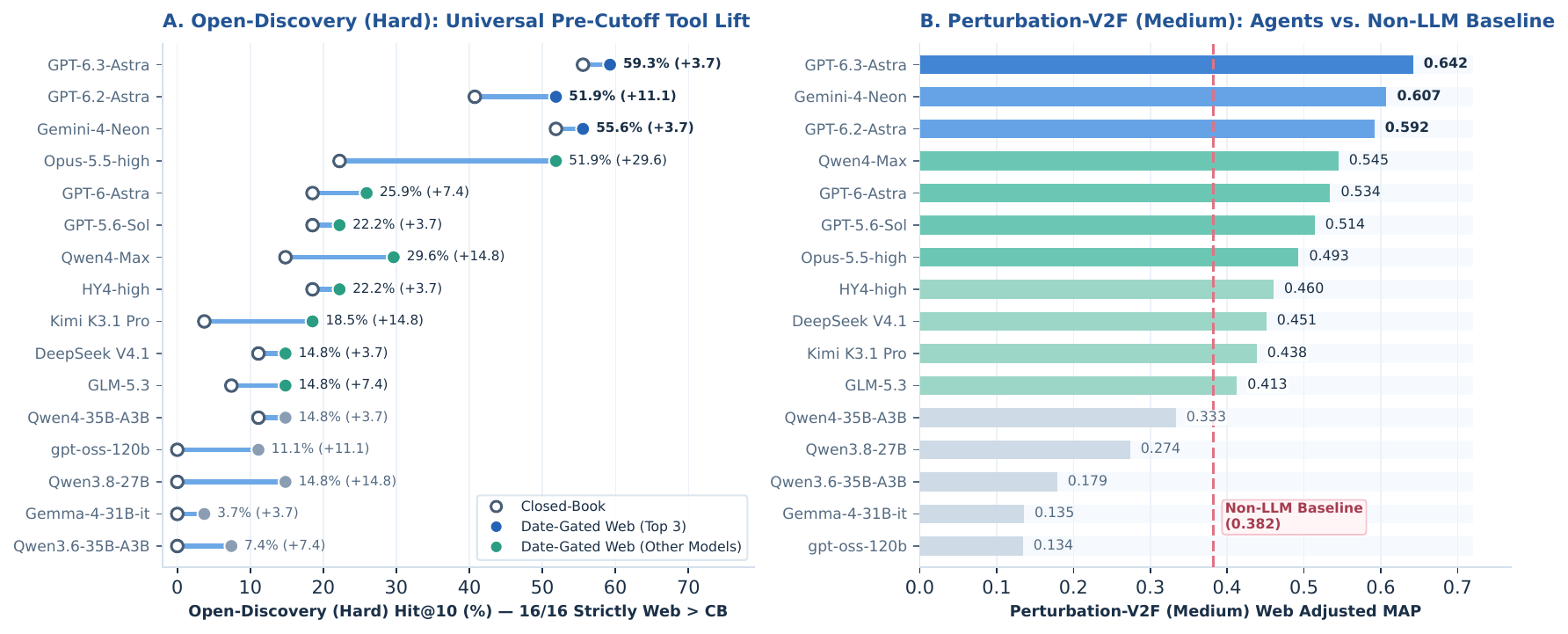}
    \caption{Track-level breakdown across all 16 agent systems. \textbf{(A)} \trackhard{}: Closed-Book vs.\ Date-Gated Web Hit@10. \textbf{(B)} \trackmed{}: Web Adjusted MAP relative to the Non-LLM Baseline (0.382, dashed line).}
    \label{fig:tracks_breakdown}
\end{figure}

\begin{figure}[!t]
    \centering
    \includegraphics[width=\linewidth]{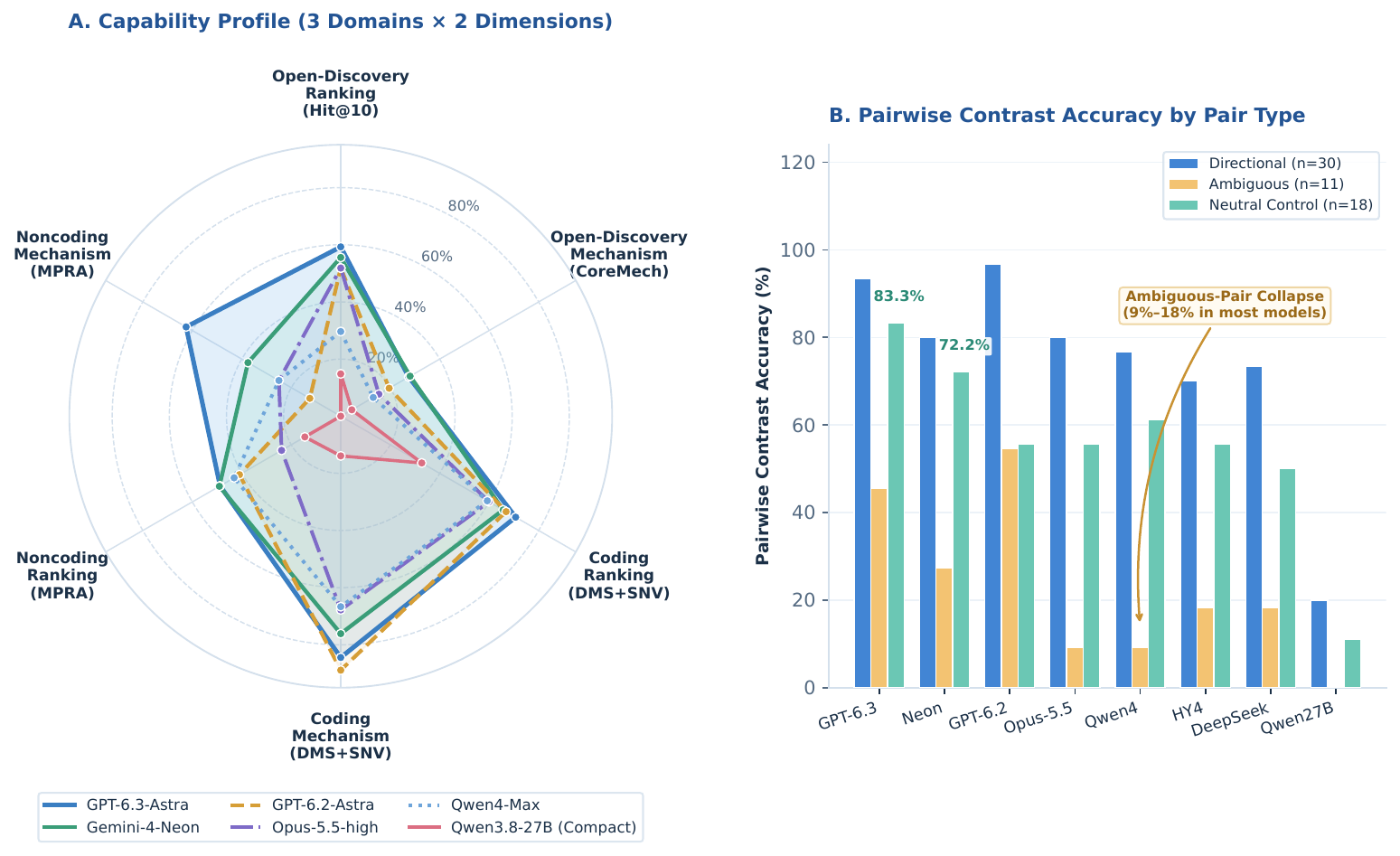}
    \caption{Capability profile and pairwise contrast accuracy. \textbf{(A)} Performance of representative flagship and compact open-weight models across the $3 \times 2$ matrix of three biological domains (Open-Discovery, Coding [DMS+SNV], and Noncoding [MPRA]) and two evaluation dimensions (Ranking and Mechanism). \textbf{(B)} Pairwise contrast accuracy across Directional ($n = 30$), Ambiguous ($n = 11$), and Neutral Control ($n = 18$) pairs for eight representative systems (full 16-system breakdown in Table~\ref{tab:pos_pass_3x3}).}
    \label{fig:capability_radar}
\end{figure}

Tables~\ref{tab:overall_v23}--\ref{tab:bench_2b_v23} report full-denominator scores across the unified benchmark, \trackhard{}, and \trackmed{}, while Figure~\ref{fig:tracks_breakdown} summarizes track-level tool lift and non-LLM baseline comparisons. To separate capability profiles beyond aggregate scores, Figure~\ref{fig:capability_radar}A decomposes representative systems along a symmetric $3 \times 2$ matrix of three biological domains---Open-Discovery, Coding (DMS+SNV), and Noncoding (MPRA)---crossed with two evaluation dimensions (\emph{Ranking} and \emph{Mechanism}). Complementing the modality-level mechanism breakdown in Table~\ref{tab:bench_2b_v23}, Figure~\ref{fig:capability_radar}B stratifies the same 59 pairwise contrasts orthogonally by pair type (Directional, Ambiguous, and Neutral Control; Section~\ref{sec:decoupled}).

\begin{table}[!t]
\centering
\caption{Unified leaderboard on \bench{} across all 16 native agent systems (full-denominator question-level means). Bold = \#1; underline = \#2.}
\label{tab:overall_v23}
\small
\resizebox{\textwidth}{!}{%
\begin{tabular}{@{}lccccc@{}}
\toprule
\rowcolor{tblhead}
\textbf{Model / Native Agent System} & \textbf{Joint ($\sqrt{S\times M}$)} & \textbf{Pass Rate} & \textbf{Web Ranking} & \textbf{Closed-Book (CB) Ranking} & \textbf{CoreMech} \\
\midrule
\rowcolor{tbltop}
\textbf{GPT-6.3-Astra (high) + Codex} & \textbf{0.5111} & \textbf{53.8\%} & \textbf{0.5460} & \textbf{0.4185} & \textbf{0.5808} \\
\underline{GPT-6.2-Astra (high) + Codex} & \underline{0.4451} & \underline{46.2\%} & 0.4844 & 0.3392 & 0.5069 \\
Gemini-4-Neon (high) + Antigravity & 0.4282 & 41.5\% & \underline{0.5217} & \underline{0.3905} & \underline{0.5138} \\
Opus-5.5-high + Claude Code & 0.3618 & 38.5\% & 0.4307 & 0.2578 & 0.4077 \\
\quad \emph{Opus-5.5-high (valid-only)$^\dagger$} & \emph{0.4055} & \emph{43.1\%} & \emph{0.4564} & \emph{0.2860} & \emph{0.4492} \\
GPT-6-Astra (high) + Codex & 0.3486 & 30.8\% & 0.3923 & 0.2246 & 0.4204 \\
GPT-5.6-Sol (high) + Codex & 0.3468 & 38.5\% & 0.3596 & 0.2135 & 0.4224 \\
Qwen4-Max + Qwen Code & 0.3225 & 33.8\% & 0.4003 & 0.1989 & 0.3929 \\
\midrule
HY4-high + CodeBuddy & 0.2716 & 24.6\% & 0.3283 & 0.2282 & 0.3583 \\
Kimi K3.1 Pro + Kimi Code & 0.2553 & 20.0\% & 0.3166 & 0.1482 & 0.3371 \\
DeepSeek V4.1 Flash + DeepSeek Harness & 0.2546 & 26.2\% & 0.3077 & 0.2083 & 0.3327 \\
GLM-5.3 + ZCode & 0.2511 & 23.1\% & 0.2931 & 0.1603 & 0.3186 \\
\midrule
Qwen4-35B-A3B + Qwen Code & 0.1462 & 12.3\% & 0.2347 & 0.0943 & 0.1833 \\
gpt-oss-120b (high) + Qwen Code & 0.0657 & 1.5\% & 0.0960 & 0.0929 & 0.1205 \\
Qwen3.8-27B + Qwen Code & 0.0430 & 1.5\% & 0.1943 & 0.0825 & 0.0827 \\
Gemma-4-31B-it + Qwen Code & 0.0399 & 1.5\% & 0.0979 & 0.0995 & 0.0718 \\
Qwen3.6-35B-A3B + Qwen Code & 0.0160 & 1.5\% & 0.1211 & 0.0982 & 0.0667 \\
\bottomrule
\end{tabular}%
}
\vspace{2pt}
\parbox{\textwidth}{\scriptsize $^\dagger$\,Excludes tasks blocked by upstream biosecurity safety-filter false positives on benign human-genetics prompts (58/65 valid on Joint and Pass Rate, 67/71 on Web Ranking, 64/71 on Closed-Book Ranking, and 59/65 on CoreMech); the primary row scores refused tasks as 0.0 under the full-denominator policy. We also attempted to evaluate Fable under the same protocol, but persistent upstream biosecurity safety-filter refusals on benign human-genetics prompts prevented a comparable full-suite run; we therefore omit it from the leaderboard.}
\end{table}

\begin{table}[!t]
\centering
\caption{\trackhard{} results across all 16 systems and deterministic GWAS baselines (27 clinical disease-gene discovery tasks; CB = Closed-Book). Bold = \#1; underline = \#2.}
\label{tab:bench_a_v23}
\small
\resizebox{\textwidth}{!}{%
\begin{tabular}{@{}lcccccccccc@{}}
\toprule
\rowcolor{tblhead}
\textbf{Model / Baseline} & \textbf{Web Rank} & \textbf{CB Rank} & \textbf{CoreMech} & \textbf{Hit@1} & \textbf{Hit@10} & \textbf{CB Hit@10} & \textbf{Rec@10} & \textbf{CB Rec@10} & \textbf{Joint} & \textbf{Pass Rate} \\
\midrule
\multicolumn{11}{@{}l}{\emph{Deterministic Non-LLM Statistical Genetics Baselines (Mounted GWAS + Pre-2022 GENCODE/GTEx Only)$^\ddagger$}} \\
GWAS Nearest-Gene / +GTEx v8 eQTL & 0.0484 & --- & --- & 0.037 & 0.074 & --- & 0.056 & --- & --- & --- \\
\midrule
\rowcolor{tbltop}
\textbf{GPT-6.3-Astra (high)} & \textbf{0.3896} & \textbf{0.4332} & \underline{0.2747} & \textbf{0.370} & \textbf{0.593} & \textbf{0.556} & \textbf{0.493} & \textbf{0.486} & \textbf{0.2697} & \textbf{29.6\%} \\
\underline{Gemini-4-Neon (high)} & \underline{0.3822} & \underline{0.4086} & \textbf{0.2802} & \underline{0.333} & \underline{0.556} & \underline{0.519} & \underline{0.465} & \underline{0.484} & \underline{0.2543} & \underline{18.5\%} \\
GPT-6.2-Astra (high) & 0.3095 & 0.3055 & 0.1957 & 0.185 & 0.519 & 0.407 & \underline{0.465} & 0.335 & 0.1960 & 14.8\% \\
Opus-5.5-high & 0.3295 & 0.1497 & 0.1543 & 0.296 & 0.519 & 0.222 & 0.401 & 0.172 & 0.1780 & 14.8\% \\
GPT-6-Astra (high) & 0.1612 & 0.1513 & 0.1231 & 0.111 & 0.259 & 0.185 & 0.186 & 0.157 & 0.1194 & 3.7\% \\
GPT-5.6-Sol (high) & 0.1082 & 0.0972 & 0.1219 & 0.074 & 0.222 & 0.185 & 0.144 & 0.137 & 0.0829 & 7.4\% \\
Qwen4-Max & 0.1653 & 0.0607 & 0.1312 & 0.148 & 0.296 & 0.148 & 0.207 & 0.120 & 0.0774 & 3.7\% \\
HY4-high & 0.1133 & 0.0845 & 0.1034 & 0.111 & 0.222 & 0.185 & 0.128 & 0.157 & 0.0720 & 3.7\% \\
Kimi K3.1 Pro & 0.1185 & 0.0325 & 0.0645 & 0.148 & 0.185 & 0.037 & 0.109 & 0.037 & 0.0690 & 0.0\% \\
GLM-5.3 & 0.0983 & 0.0213 & 0.0880 & 0.111 & 0.148 & 0.074 & 0.102 & 0.056 & 0.0632 & 3.7\% \\
DeepSeek V4.1 Flash & 0.0741 & 0.0431 & 0.0725 & 0.074 & 0.148 & 0.111 & 0.083 & 0.083 & 0.0548 & 7.4\% \\
\midrule
Qwen3.8-27B & 0.0650 & 0.0000 & 0.0448 & 0.037 & 0.148 & 0.000 & 0.093 & 0.000 & 0.0335 & 0.0\% \\
Qwen4-35B-A3B & 0.0747 & 0.0482 & 0.0154 & 0.074 & 0.148 & 0.111 & 0.093 & 0.093 & 0.0250 & 0.0\% \\
Gemma-4-31B-it & 0.0370 & 0.0000 & 0.0000 & 0.037 & 0.037 & 0.000 & 0.037 & 0.000 & 0.0000 & 0.0\% \\
gpt-oss-120b (high) & 0.0341 & 0.0000 & 0.0000 & 0.000 & 0.111 & 0.000 & 0.065 & 0.000 & 0.0000 & 0.0\% \\
Qwen3.6-35B-A3B & 0.0273 & 0.0000 & 0.0000 & 0.000 & 0.074 & 0.000 & 0.056 & 0.000 & 0.0000 & 0.0\% \\
\bottomrule
\end{tabular}%
}
\vspace{2pt}
\parbox{\textwidth}{\scriptsize $^\ddagger$\,Both greedy $\pm 500\,\text{kb}$ GWAS clumping mapped to nearest non-excluded GENCODE v26 gene body/TSS and the same pipeline prioritizing GTEx v8 lead-variant cis-eQTLs score 0.0484 overall (0.1005 nDCG@10, 2/13 Hit@10 on Strong GWAS; 0.000 on Subthreshold and No-GWAS rare diseases where tabular GWAS signals are absent or subthreshold).}
\end{table}

\begin{table}[!t]
\centering
\caption{\trackmed{} results across all 16 systems and deterministic pre-cutoff bioinformatics baselines (44 ranking tasks, 38 mechanistic tasks; CB = Closed-Book). Bold = \#1; underline = \#2.}
\label{tab:bench_2b_v23}
\small
\resizebox{\textwidth}{!}{%
\begin{tabular}{@{}lccccccc@{}}
\toprule
\rowcolor{tblhead}
\textbf{Model / Baseline} & \textbf{Web Rank} & \textbf{CB Rank} & \textbf{Mech} & \textbf{Web Sub (DMS/MPRA/SNV)} & \textbf{Mech Sub (DMS/MPRA/SNV)} & \textbf{Joint} & \textbf{Pass Rate} \\
\midrule
\multicolumn{8}{@{}l}{\emph{Deterministic Non-LLM Bioinformatics Baselines (Local Pre-Cutoff Assets Only)}} \\
BLOSUM62 only (Coding) & 0.1561 & --- & --- & 0.136 / --- / 0.206 & --- & --- & --- \\
AlphaFold v2 Burial$\times$pLDDT (Coding) & 0.3325 & --- & --- & 0.295 / --- / 0.425 & --- & --- & --- \\
ENCODE SCREEN cCRE + phastCons (MPRA) & 0.2557 & --- & --- & --- / 0.256 / --- & --- & --- & --- \\
\textbf{Non-LLM Baseline (Combined)} & \textbf{0.3823} & --- & --- & 0.409 / 0.256 / 0.500 & --- & --- & --- \\
\midrule
\rowcolor{tbltop}
\textbf{GPT-6.3-Astra (high)} & \textbf{0.6421} & \textbf{0.4096} & \textbf{0.7982} & \textbf{0.701} / \underline{0.488} / \textbf{0.720} & 0.794 / \textbf{0.625} / \textbf{0.963} & \textbf{0.6826} & \textbf{71.1\%} \\
\underline{GPT-6.2-Astra (high)} & 0.5917 & 0.3598 & \underline{0.7281} & 0.654 / 0.409 / \underline{0.702} & \textbf{0.857} / 0.125 / \textbf{0.963} & \underline{0.6220} & \underline{68.4\%} \\
Gemini-4-Neon (high) & \underline{0.6073} & \underline{0.3793} & 0.6798 & \underline{0.679} / \textbf{0.490} / 0.600 & \underline{0.841} / \underline{0.375} / 0.574 & 0.5517 & 57.9\% \\
GPT-5.6-Sol (high) & 0.5139 & 0.2848 & 0.6360 & 0.617 / 0.311 / 0.555 & 0.786 / 0.062 / 0.796 & 0.5344 & 60.5\% \\
GPT-6-Astra (high) & 0.5341 & 0.2695 & 0.6316 & 0.622 / 0.317 / 0.632 & 0.786 / 0.125 / 0.722 & 0.5115 & 50.0\% \\
Qwen4-Max & 0.5446 & 0.2837 & 0.5789 & 0.583 / 0.431 / 0.614 & 0.651 / 0.250 / 0.704 & 0.4966 & 55.3\% \\
Opus-5.5-high & 0.4928 & 0.3242 & 0.5877 & 0.605 / 0.239 / 0.584 & 0.698 / 0.250 / 0.630 & 0.4924 & 55.3\% \\
\quad \emph{Opus-5.5-high (valid-only)$^\dagger$} & \emph{0.5289} & \emph{0.3753} & \emph{0.6979} & \emph{0.666 / 0.239 / 0.658} & \emph{0.772 / 0.333 / 0.810} & \emph{0.5847} & \emph{65.6\%} \\
HY4-high & 0.4602 & 0.3164 & 0.5395 & 0.522 / 0.289 / 0.557 & 0.635 / 0.188 / 0.630 & 0.4134 & 39.5\% \\
DeepSeek V4.1 Flash & 0.4510 & 0.3098 & 0.5175 & 0.540 / 0.222 / 0.563 & 0.548 / 0.125 / 0.796 & 0.3965 & 39.5\% \\
Kimi K3.1 Pro & 0.4382 & 0.2191 & 0.5307 & 0.443 / 0.417 / 0.458 & 0.722 / 0.000 / 0.556 & 0.3876 & 34.2\% \\
GLM-5.3 & 0.4126 & 0.2455 & 0.4825 & 0.526 / 0.064 / 0.639 & 0.532 / 0.000 / 0.796 & 0.3846 & 36.8\% \\
\midrule
Qwen4-35B-A3B & 0.3329 & 0.1225 & 0.3026 & 0.394 / 0.073 / 0.559 & 0.381 / 0.000 / 0.389 & 0.2323 & 21.1\% \\
gpt-oss-120b (high) & 0.1340 & 0.1498 & 0.2061 & 0.118 / 0.104 / 0.218 & 0.286 / 0.000 / 0.204 & 0.1123 & 2.6\% \\
Gemma-4-31B-it & 0.1353 & 0.1605 & 0.1228 & 0.128 / 0.032 / 0.304 & 0.135 / 0.000 / 0.204 & 0.0682 & 2.6\% \\
Qwen3.8-27B & 0.2736 & 0.1331 & 0.1096 & 0.342 / 0.145 / 0.291 & 0.167 / 0.000 / 0.074 & 0.0498 & 2.6\% \\
Qwen3.6-35B-A3B & 0.1786 & 0.1584 & 0.1140 & 0.121 / 0.252 / 0.215 & 0.190 / 0.000 / 0.037 & 0.0273 & 2.6\% \\
\bottomrule
\end{tabular}%
}
\vspace{2pt}
\parbox{\textwidth}{\scriptsize $^\dagger$\,Excludes tasks blocked by upstream biosecurity safety-filter false positives (41/44 valid on Web Ranking, 38/44 on Closed-Book, and 32/38 on Mech: 19/21 DMS, 6/8 MPRA, 7/9 SNV); the primary row scores refused tasks as 0.0.}
\end{table}

\paragraph{Key Findings.}
Tables~\ref{tab:overall_v23}--\ref{tab:bench_2b_v23} and Figures~\ref{fig:tracks_breakdown}--\ref{fig:capability_radar} confirm that our stratified task design cleanly separates model capabilities and exposes shared failure modes:
\begin{itemize}[leftmargin=1.5em, itemsep=2.5pt, topsep=2pt]
    \item \textbf{Leaders, Positive Alignment, and Calibration.} On point estimates (Table~\ref{tab:overall_v23}), \textbf{GPT-6.3-Astra} ranks \#1 (0.5111 Joint, 53.8\% Pass Rate), followed by \textbf{GPT-6.2-Astra} (0.4451 Joint, 46.2\% Pass) and \textbf{Gemini-4-Neon} (0.4282 Joint; \#2 on Web Ranking at 0.5217 and CoreMech at 0.5138, and \#1 on Open-Discovery CoreMech at 0.2802 and MPRA ranking at 0.490). Pairwise Joint differences among these top three are not statistically significant under question-level ($p = 0.064\text{--}0.703$) or study-clustered ($C = 43$, $p = 0.133\text{--}0.725$) Monte Carlo permutation tests, though GPT-6.3 beats GPT-6.2 on Web Ranking (nominal $p = 0.0075$), cross-tier gaps remain significant under study clustering ($p \le 0.032$), and GPT-6.3's leave-one-study-out Joint lead widens to $+0.110$ (Appendix~\ref{app:stats}). A supplementary check requiring at least one credited positive-variant contrast on the 61 positive-probed tasks preserves the top-three ordering (GPT-6.3 shifts from 55.7\% to 52.5\%, GPT-6.2 49.2\%, Gemini-4-Neon 41.0\%; full 16-model results in Appendix Table~\ref{tab:pos_pass_3x3}). In Figure~\ref{fig:capability_radar}A--B, flagship systems cluster closely on clear \textbf{Directional} contrasts (67--97\%) and coding ranking, but split sharply on calibration: on \textbf{Ambiguous} pairs, most non-GPT flagships drop to 9--27\% (and four of five compact open models to 0\%, with Qwen4-35B-A3B at 18.2\%) by forcing a winner instead of abstaining, and on \textbf{Neutral Control} pairs only GPT-6.3-Astra (83.3\%) and Gemini-4-Neon (72.2\%) reliably avoid fabricating differences (vs.\ 28--61\% across the other nine flagships and 11--28\% for compact open models; Table~\ref{tab:pos_pass_3x3}, Appendix~\ref{sec:turn2_calib}). This explains why Gemini-4-Neon trails GPT-6.2/6.3 on SNV Mech (0.574 vs.\ 0.963): across all six missed SNV pairs, it had valid AlphaFold grounding (6/6) yet forced winners on all three Ambiguous pairs (0/3) and made factual overclaims on two others.
    \item \textbf{Open-World Discovery vs.\ Closed-Pool Prioritization.} Comparing Tables~\ref{tab:bench_a_v23} and~\ref{tab:bench_2b_v23}, \trackhard{} lags \trackmed{} by 16--41 points across flagship models and 10--26 points across compact open models (e.g., GPT-6.3-Astra scores 0.390 nDCG@10 and 29.6\% Pass Rate on Open-Discovery vs.\ 0.642 Adjusted MAP and 71.1\% Pass Rate on Perturbation-V2F). Unlike closed-pool ranking, genome-wide discovery demands broad hypothesis generation: in Table~\ref{tab:bench_a_v23}, lower-ranked models show nearly flat Hit@1 $\to$ Hit@10 curves (DeepSeek $0.074 \to 0.148$, GLM $0.111 \to 0.148$), rarely recovering when rank \#1 misses, whereas top systems climb sharply (GPT-6.2 $0.185 \to 0.519$, GPT-6.3 $0.370 \to 0.593$, Opus-5.5 $0.296 \to 0.519$), opening a $5\text{--}6\times$ gap in Recall@10.
    \item \textbf{Coding vs.\ Noncoding Asymmetry Across Perturbation-V2F Subtypes.} Stratifying \trackmed{} by experimental modality (Table~\ref{tab:bench_2b_v23}) shows that nearly all flagship models achieve strong accuracy on \textbf{coding} assays---\textbf{DMS} (up to 0.701 Adjusted MAP / 0.857 Mech) and endogenous \textbf{SNV} editing (up to 0.720 Adjusted MAP / 0.963 Mech)---where 3D AlphaFold structural geometry provides a direct signal, yet drop sharply on \textbf{noncoding} distal \textbf{MPRA} enhancers (0.032--0.490 Adjusted MAP; 0.000--0.250 Mech for 14 of 16 systems, with only GPT-6.3-Astra reaching 0.625). Our $3 \times 3$ Assay $\times$ Pair Class breakdown (Table~\ref{tab:pos_pass_3x3}) separates two factors behind this drop: Turn-1 MPRA ranking independently shows that noncoding prioritization is harder than coding, while Turn-2 MPRA mechanism is also weighted toward Neutral Controls (8 Neutral, 2 Directional, and 2 Ambiguous pairs, reflecting sparser pre-2022 noncoding positive anchors). For example, GPT-6.2 scores 1.000 (2/2) on MPRA Directional pairs yet 0.000 (0/8) on MPRA Neutral Controls by over-interpreting eQTL/motif cues, whereas GPT-6.3 reaches 0.750 (6/8) on Neutral Controls while keeping 2/2 on Directional; mid-tier (Tier~3) and compact open models score at most 1/2 on Directional and 0--2/8 on Neutral pairs (Table~\ref{tab:pos_pass_3x3}, Appendix~\ref{sec:case_studies}).
    \item \textbf{Tool Lift vs.\ Non-LLM Baselines.} Under Date-Gated Web, all 16 systems improve Open-Discovery Hit@10 over Closed-Book (Table~\ref{tab:bench_a_v23}, Figure~\ref{fig:tracks_breakdown}A), although GPT-6.3-Astra's aggregate Open-Discovery nDCG@10 dips slightly ($0.4332 \to 0.3896$). Stratifying GPT-6.3 by input regime explains why: Web tools \emph{lower} its nDCG@10 on GWAS-accompanied tasks (Strong GWAS $0.501 \to 0.378$; Subthreshold $0.289 \to 0.277$) where noisy or canonical peaks crowd out pathway priors, yet \emph{improve} it on GWAS-free rare diseases ($0.479 \to 0.565$) where agents freely synthesize expression and pre-cutoff literature (Appendix~\ref{sec:diagnostics}). Relative to deterministic pre-cutoff pipelines under matched inputs, frontier agents show clear gains on both tracks: on the directly comparable Strong GWAS subset ($n = 13$), GPT-6.3 reaches 0.378 nDCG@10 vs.\ 0.101 for the GWAS Nearest-Gene / GTEx eQTL baseline ($3.76\times$; overall 0.0484, as tabular GWAS pipelines cannot process GWAS-free clinical phenotypes); on \trackmed{}, all 11 flagship models add $+0.14$ to $+0.27$ Adjusted MAP with tools and beat the 0.3823 Non-LLM Baseline by up to $+68\%$, whereas all five compact open-weight models (3B--31B active parameters) remain below it (Table~\ref{tab:bench_2b_v23}, Figure~\ref{fig:tracks_breakdown}B), while deterministic baselines provide zero mechanistic proofs.
\end{itemize}

\subsection{Memorization and Tool-Grounded Reasoning}
\label{sec:anti_memorization}

\begin{figure}[!t]
    \centering
    \includegraphics[width=\linewidth]{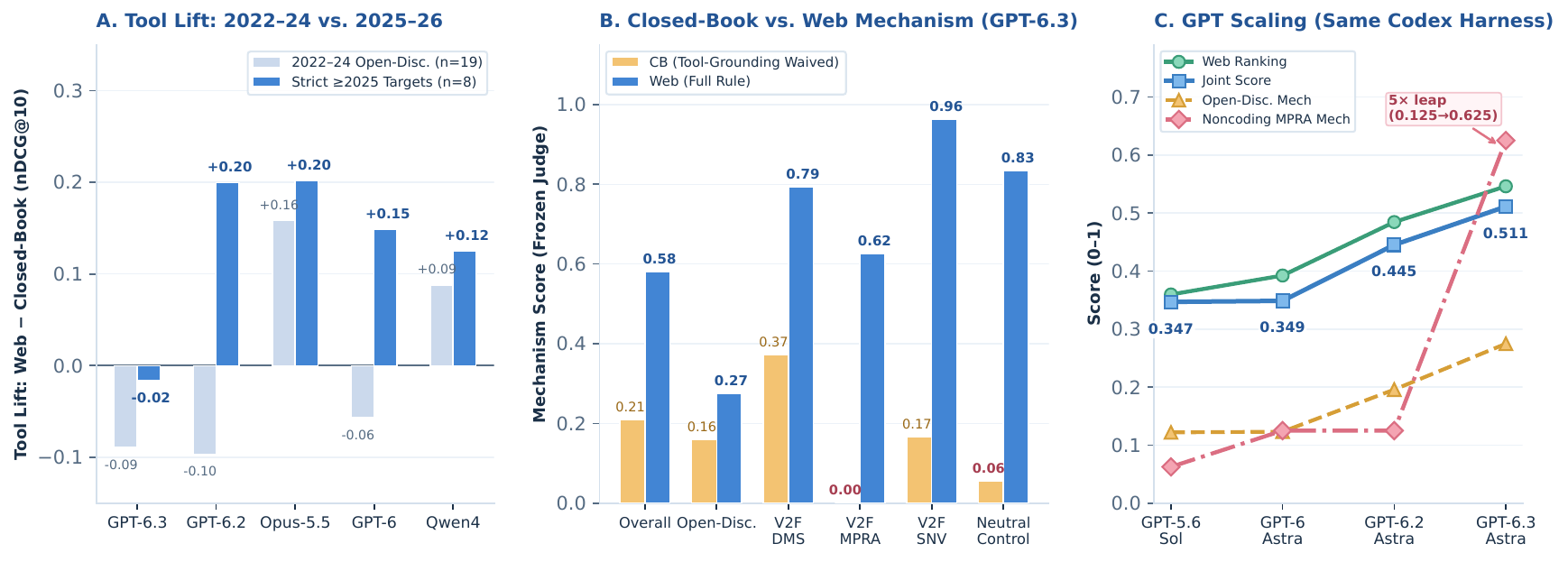}
    \caption{Temporal tool lift, closed-book mechanism ablation, and within-harness scaling. \textbf{(A)} Open-Discovery tool lift (Web minus Closed-Book nDCG@10) on 2022--24 tasks ($n = 19$) vs.\ strict target-level $\ge 2025$ discoveries ($n = 8$ tasks, scoring only the 11 gold targets first confirmed $\ge 2025$). \textbf{(B)} Mechanism scores on GPT-6.3-Astra across all 65 tasks, comparing memory-only Closed-Book (with tool-grounding checks waived) against Date-Gated Web under the full rule. \textbf{(C)} Performance across four GPT generations inside the identical Codex harness.}
    \label{fig:anti_mem_scaling}
\end{figure}

Because frontier models are pretrained on recent literature, evaluating prospective discovery requires separating parametric recall from tool-grounded reasoning. Figure~\ref{fig:anti_mem_scaling}A--B and Tables~\ref{tab:temporal_zm}--\ref{tab:cb_mech_ablation} audit how residual pretraining overlap affects ranking and why mechanistic verification is required to prevent memorization from inflating end-to-end scores.

\begin{table}[!t]
\centering
\caption{Tool lift across publication windows (2022--24 vs.\ 2025--26, with Open-Discovery 2025--26 scored strictly on the 11 gold targets first confirmed $\ge 2025$) and Tool Recovery Rate (fraction of closed-book failures with $\text{CB} \le 0.05$ recovered to $\text{Web} \ge 0.30$) across all 16 systems.}
\label{tab:temporal_zm}
\small
\resizebox{\textwidth}{!}{%
\begin{tabular}{@{}lccccc@{}}
\toprule
\rowcolor{tblhead}
\textbf{Model} & \textbf{Open-Disc.\ 2022--24 (CB$\to$Web)} & \textbf{Open-Disc.\ Strict $\ge$2025 (CB$\to$Web)} & \textbf{V2F 2022--24 (CB$\to$Web)} & \textbf{V2F 2025--26 (CB$\to$Web)} & \textbf{Tool Recovery Rate} \\
\midrule
\rowcolor{tbltop}
GPT-6.3-Astra & 0.464 $\to$ 0.375 & 0.281 $\to$ 0.264 & 0.387 $\to$ \textbf{0.709} & 0.463 $\to$ 0.481 & 0.200 (4/20) \\
GPT-6.2-Astra & 0.371 $\to$ 0.274 & 0.102 $\to$ 0.302 & 0.356 $\to$ 0.637 & 0.369 $\to$ 0.484 & 0.292 (7/24) \\
Gemini-4-Neon & 0.400 $\to$ \textbf{0.381} & 0.290 $\to$ \textbf{0.306} & 0.341 $\to$ 0.653 & 0.471 $\to$ \textbf{0.499} & \textbf{0.364 (8/22)} \\
Opus-5.5-high & 0.140 $\to$ 0.298 & 0.000 $\to$ 0.202 & 0.304 $\to$ 0.535 & 0.371 $\to$ 0.393 & 0.296 (8/27) \\
GPT-6-Astra & 0.142 $\to$ 0.085 & 0.125 $\to$ 0.273 & 0.255 $\to$ 0.579 & 0.304 $\to$ 0.426 & 0.229 (8/35) \\
GPT-5.6-Sol & 0.098 $\to$ 0.097 & 0.025 $\to$ 0.138 & 0.259 $\to$ 0.544 & 0.347 $\to$ 0.441 & 0.200 (7/35) \\
Qwen4-Max & 0.080 $\to$ 0.168 & 0.000 $\to$ 0.125 & 0.258 $\to$ 0.573 & 0.345 $\to$ 0.476 & 0.278 (10/36) \\
HY4-high & 0.060 $\to$ 0.095 & 0.125 $\to$ 0.125 & 0.302 $\to$ 0.459 & 0.351 $\to$ 0.463 & 0.121 (4/33) \\
Kimi K3.1 Pro & 0.046 $\to$ 0.085 & 0.000 $\to$ 0.125 & 0.240 $\to$ 0.469 & 0.170 $\to$ 0.365 & 0.270 (10/37) \\
DeepSeek V4.1 & 0.055 $\to$ 0.085 & 0.000 $\to$ 0.000 & 0.312 $\to$ 0.447 & 0.305 $\to$ 0.461 & 0.135 (5/37) \\
GLM-5.3 & 0.030 $\to$ 0.085 & 0.000 $\to$ 0.054 & 0.223 $\to$ 0.410 & 0.300 $\to$ 0.419 & 0.257 (9/35) \\
\midrule
Qwen4-35B-A3B & 0.069 $\to$ 0.096 & 0.000 $\to$ 0.000 & 0.124 $\to$ 0.371 & 0.118 $\to$ 0.242 & 0.140 (6/43) \\
gpt-oss-120b & 0.000 $\to$ 0.042 & 0.000 $\to$ 0.000 & 0.111 $\to$ 0.140 & 0.243 $\to$ 0.121 & 0.105 (4/38) \\
Qwen3.8-27B & 0.000 $\to$ 0.083 & 0.000 $\to$ 0.038 & 0.149 $\to$ 0.256 & 0.096 $\to$ 0.316 & 0.200 (9/45) \\
Gemma-4-31B-it & 0.000 $\to$ 0.053 & 0.000 $\to$ 0.000 & 0.128 $\to$ 0.098 & 0.239 $\to$ 0.224 & 0.023 (1/44) \\
Qwen3.6-35B-A3B & 0.000 $\to$ 0.039 & 0.000 $\to$ 0.000 & 0.154 $\to$ 0.189 & 0.168 $\to$ 0.155 & 0.140 (6/43) \\
\bottomrule
\end{tabular}%
}
\end{table}

\paragraph{Ranking Leakage on Legacy Open-Discovery vs.\ Target-Level Splits and V2F.}
Comparing Closed-Book against Date-Gated Web across time splits (Table~\ref{tab:temporal_zm}, Figure~\ref{fig:anti_mem_scaling}A) shows that on 2022--24 Open-Discovery ($n = 19$), the strongest models (GPT-6.3, GPT-6.2, Gemini-4-Neon) score higher in closed-book nDCG@10 for two combined reasons: partial pretraining recall on older discoveries, and \emph{over-reliance on the mounted GWAS table} under Web---where agents let HLA or unrelated peaks crowd top ranks, or stop after only 2--4 of 10 slots, demoting or dropping plausible pathway candidates (Appendix~\ref{sec:diagnostics}). To avoid counting earlier co-discoveries in the recent window (where 4 of the 8 recent diseases also include 7 gold genes confirmed in 2022--24), Table~\ref{tab:temporal_zm} scores Open-Discovery 2025--26 strictly on the 11 gold targets first confirmed in 2025--26. Under this strict split, 9 of 16 systems gain from tools---including GPT-6.2 ($+0.200$), Opus-5.5 ($+0.202$), GPT-6 ($+0.148$), Qwen4-Max ($+0.125$), Kimi ($+0.125$), GPT-5.6-Sol ($+0.113$), and Gemini-4-Neon ($+0.016$)---while 6 stay flat and GPT-6.3 dips slightly ($0.281 \to 0.264$, $-0.016$). On GPT-6.3, closed-book and Web match on 7 of 8 tasks (same 3/8 Hit@10; all 16/16 models score 0.000 in closed-book on the July 2026 discovery): the entire $-0.016$ dip comes from one mitochondrial complex~I subunit shifting from rank~\#2 to~\#3, while two of its three closed-book hits reflect narrow pre-2022 pathway priors (including a May 2026 discovery) and only one mid-2025 gene suggests possible pretraining overlap. Because the two Open-Discovery windows also differ in input regime (13 Strong / 6 Subthreshold GWAS in 2022--24 vs.\ 0 Strong / 2 Subthreshold / 6 No-GWAS rare diseases in 2025--26), Open-Discovery splits reflect both reduced overlap and regime shifts. On closed-book failures ($\text{CB} \le 0.05$; Tool Recovery Rate), frontier leaders recover 20.0--36.4\% of missed tasks to $\text{Web} \ge 0.30$ (stronger models like GPT-6.3 fail only 20 tasks vs.\ 35--45 for weaker ones, leaving a harder residual set). \textbf{\trackmed{} gives a cleaner memorization-resistance check} because both windows span all three modalities (DMS, SNV, MPRA) drawn blindly from large supplementary matrices: 9 of 11 flagships show no closed-book decay from 2022--24 to 2025--26 (only Kimi drops from 0.240 to 0.170; DeepSeek is flat at 0.312 vs.\ 0.305), and all 11 flagships gain from tools in both windows ($+0.14$ to $+0.32$ on 2022--24; $+0.02$ to $+0.20$ on 2025--26).

\paragraph{Mechanistic Verification Reduces Credit for Unsupported Recall.}
Because target names alone can still be partially guessed from pretraining on older open-world diseases, \bench{} pairs ranking with trajectory-grounded mechanistic verification. Under our main grading rule, closed-book runs automatically score 0.000 on CoreMech because they have no access to sandbox files or web tools to ground quantitative claims. To verify that this gap is not merely an artifact of requiring tool receipts, we re-scored all 65 closed-book trajectories of the strongest closed-book model (GPT-6.3-Astra) using the identical frozen judge while \emph{waiving all tool- and file-grounding checks}---grading memory-only prose purely on scientific accuracy and factual consistency (Table~\ref{tab:cb_mech_ablation}, Figure~\ref{fig:anti_mem_scaling}B). Even under this best-case upper bound, closed-book mechanistic accuracy reaches only 0.2100 overall vs.\ 0.5808 with Date-Gated Web ($2.77\times$ higher), dropping to 0.1599 vs.\ 0.2747 on Open-Discovery and collapsing to 0.000 on noncoding MPRA enhancers and 0.056 on Neutral Control pairs ($15\times$ behind Web). While an agent could still recall a gene name and then search for pre-cutoff supporting evidence, these results confirm that memory alone cannot reconstruct verifiable quantitative mechanisms---meaning joint ranking-plus-mechanism scoring substantially reduces credit for unsupported recall.

\begin{table}[!t]
\centering
\caption{Closed-book vs.\ Date-Gated Web mechanism scores for GPT-6.3-Astra across all 65 mechanism tasks (frozen judge). Because closed-book runs lack tool access, they score 0.000 under the full grounding rule; the middle column waives tool-grounding checks to grade memory-only prose on scientific content alone.}
\label{tab:cb_mech_ablation}
\small
\resizebox{\textwidth}{!}{%
\begin{tabular}{@{}lccc@{}}
\toprule
\rowcolor{tblhead}
\textbf{Evaluation Slice (GPT-6.3-Astra)} & \textbf{CB (Full Rule)} & \textbf{CB (Tool-Grounding Waived)} & \textbf{Web (Full Rule)} \\
\midrule
\rowcolor{tbltop}
\textbf{Overall CoreMech} & 0.0000 & 0.2100 & \textbf{0.5808} ($2.77\times$) \\
\midrule
\trackhard{} & 0.0000 & 0.1599 & \textbf{0.2747} ($1.72\times$) \\
\trackmed{} & 0.0000 & 0.2456 & \textbf{0.7982} ($3.25\times$) \\
\quad \emph{By Subtype (DMS / MPRA / SNV)} & --- & \emph{0.373 / \textbf{0.000} / 0.167} & \emph{0.794 / \textbf{0.625} / \textbf{0.963}} \\
\quad \emph{By Pair Type (Directional / Ambiguous / Neutral)} & --- & \emph{0.400 / 0.182 / \textbf{0.056}} & \emph{0.933 / 0.455 / \textbf{0.833}} \\
\bottomrule
\end{tabular}%
}
\end{table}

\subsection{Within-Harness Scaling}
\label{sec:scaling}

Holding the agent harness fixed isolates how base-model generation and parameter scale shape scientific discovery. Inside the identical Codex harness (Figure~\ref{fig:anti_mem_scaling}C, Tables~\ref{tab:overall_v23}--\ref{tab:bench_2b_v23}), tracking four successive GPT generations reveals a clear inflection after GPT-6: performance is nearly flat from GPT-5.6-Sol to GPT-6-Astra (Joint $0.347 \to 0.349$, CoreMech $0.422 \to 0.420$), then accelerates across two consecutive large leaps. The first jump (GPT-6 $\to$ GPT-6.2) drives broad gains across Web Ranking ($+0.092$), CoreMech ($+0.087$), Joint ($+0.097$), and Pass Rate ($30.8\% \to 46.2\%$), while noncoding MPRA mechanism remains stalled at 0.125. The second jump (GPT-6.2 $\to$ GPT-6.3) sustains a comparable slope on aggregate metrics (Joint $+0.066$, Web Ranking $+0.062$, CoreMech $+0.074$; overall $+47.4\%$ Joint over GPT-5.6-Sol, $p = 0.0004$) while breaking two stubborn bottlenecks: Open-Discovery Pass Rate doubles ($14.8\% \to 29.6\%$) and noncoding MPRA mechanistic accuracy leaps $5\times$ ($0.125 \to 0.625$). This post-GPT-6 acceleration suggests that recent frontier model iterations are increasingly strengthening deep scientific and multi-omics reasoning, reflecting growing emphasis on AI-for-Science capabilities.

By contrast, holding the Qwen Code harness fixed reveals both rapid generational progress among compact open-weight models and a persistent scale gap relative to flagships (Tables~\ref{tab:overall_v23}--\ref{tab:bench_2b_v23}, Figure~\ref{fig:tracks_breakdown}B). Upgrading from Qwen3.6-35B-A3B to Qwen4-35B-A3B at the exact same 3B-active MoE footprint lifts Joint $9\times$ ($0.016 \to 0.146$, $p = 0.0002$), Pass Rate $8\times$ ($1.5\% \to 12.3\%$), and Web Ranking nearly $2\times$ ($0.121 \to 0.235$, $p = 0.0139$), clearly outpacing Gemma-4-31B-it (Joint 0.040), Qwen3.8-27B (0.043), and gpt-oss-120b (0.066). Even so, Qwen4-35B-A3B still trails flagship Qwen4-Max ($0.323$, $p = 0.0001$) by more than $2\times$, and all five compact or earlier-generation open-weight models (3B--31B active parameters) remain below the Non-LLM Baseline (0.3823) on \trackmed{}.

\subsection{Failure Modes and Compute Efficiency}
\label{sec:failure_efficiency}

\begin{figure}[!t]
    \centering
    \includegraphics[width=\linewidth]{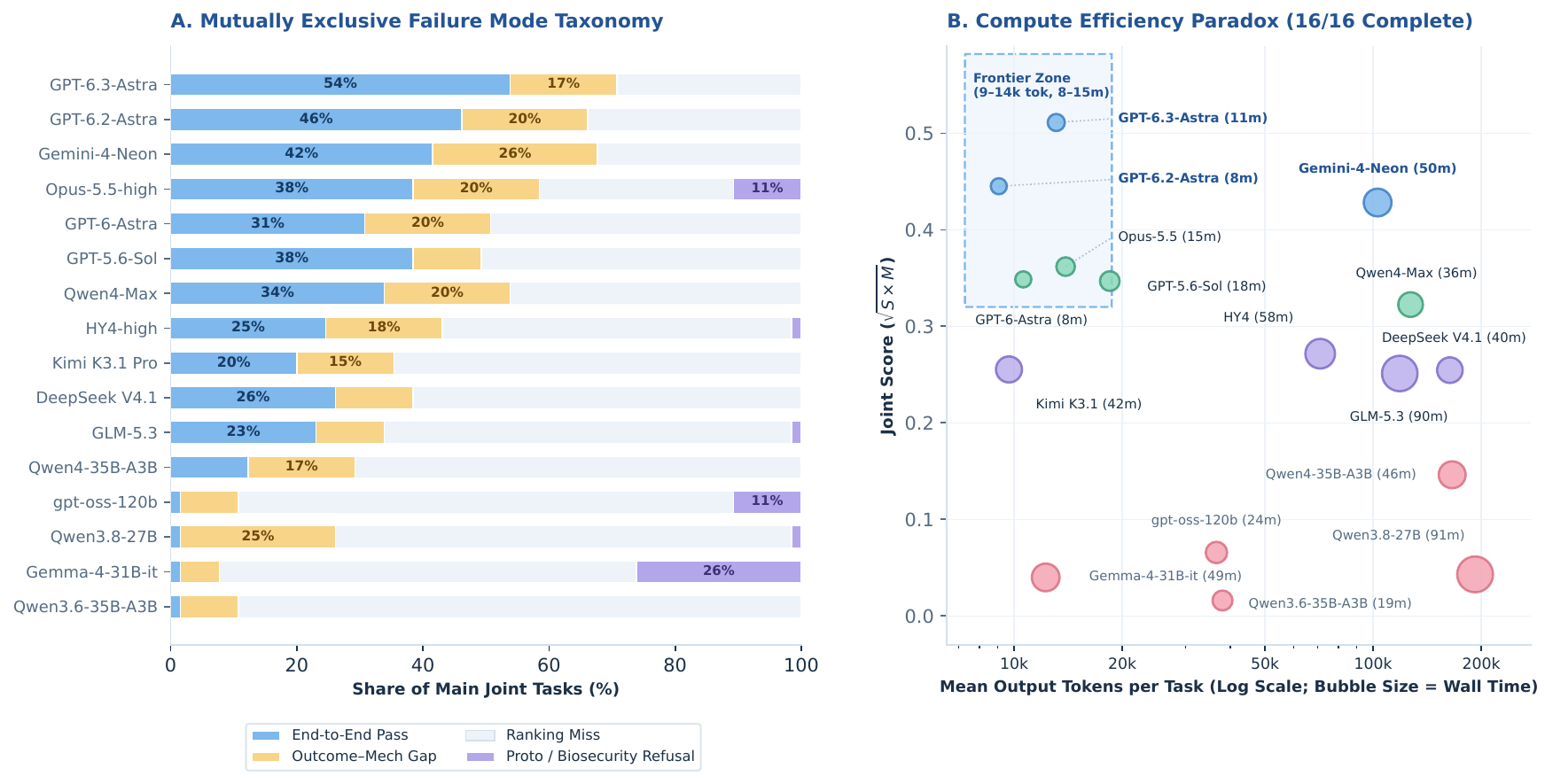}
    \caption{Failure taxonomy and compute efficiency across all 16 systems. \textbf{(A)} Mutually exclusive breakdown of all 65 Joint tasks into End-to-End Pass, Outcome--Mechanism Gap, Ranking Miss, and Protocol/Biosecurity Refusal. \textbf{(B)} Joint Score vs.\ mean Turn-1 output tokens (log scale; bubble area scales with mean wall-clock time).}
    \label{fig:failure_efficiency}
\end{figure}

To understand \emph{why} trajectories fail and how much test-time compute each system consumes, Figure~\ref{fig:failure_efficiency} and Tables~\ref{tab:failure_taxonomy}--\ref{tab:efficiency} partition all 65 Joint tasks into four mutually exclusive outcomes: \textbf{End-to-End Pass} (both target ranking and mechanistic proof succeed, $\text{RankPass}_q \wedge M_q \ge 0.5$), \textbf{Outcome--Mechanism Gap} (target ranking passes, $\text{RankPass}_q$, yet mechanistic proof fails, $M_q < 0.5$), \textbf{Ranking Miss} (target ranking itself fails), and \textbf{Protocol / Refusal} (timeout, malformed output crash, or upstream biosecurity refusal).

\begin{table}[!ht]
\centering
\caption{Mutually exclusive breakdown of all 65 Joint tasks across the four outcome categories (task counts and shares).}
\label{tab:failure_taxonomy}
\small
\begin{tabular*}{\textwidth}{@{\extracolsep{\fill}}lcccc@{}}
\toprule
\rowcolor{tblhead}
\textbf{Model} & \textbf{End-to-End Pass} & \textbf{Outcome--Mech Gap} & \textbf{Ranking Miss} & \textbf{Proto / Refusal} \\
\midrule
\rowcolor{tbltop}
GPT-6.3-Astra (high) & \textbf{35 (53.8\%)} & 11 (0.169) & 19 (0.292) & 0 (0.000) \\
GPT-6.2-Astra (high) & 30 (46.2\%) & 13 (0.200) & 22 (0.338) & 0 (0.000) \\
Gemini-4-Neon (high) & 27 (41.5\%) & 17 (0.262) & 21 (0.323) & 0 (0.000) \\
Opus-5.5-high & 25 (38.5\%) & 13 (0.200) & 20 (0.308) & \textbf{7 (0.108)} \\
GPT-5.6-Sol (high) & 25 (38.5\%) & 7 (0.108) & 33 (0.508) & 0 (0.000) \\
Qwen4-Max & 22 (33.8\%) & 13 (0.200) & 30 (0.462) & 0 (0.000) \\
GPT-6-Astra (high) & 20 (30.8\%) & 13 (0.200) & 32 (0.492) & 0 (0.000) \\
DeepSeek V4.1 Flash & 17 (26.2\%) & 8 (0.123) & 40 (0.615) & 0 (0.000) \\
HY4-high & 16 (24.6\%) & 12 (0.185) & 36 (0.554) & 1 (0.015) \\
GLM-5.3 & 15 (23.1\%) & 7 (0.108) & 42 (0.646) & 1 (0.015) \\
Kimi K3.1 Pro & 13 (20.0\%) & 10 (0.154) & 42 (0.646) & 0 (0.000) \\
\midrule
Qwen4-35B-A3B & 8 (12.3\%) & 11 (0.169) & 46 (0.708) & 0 (0.000) \\
gpt-oss-120b (high) & 1 (1.5\%) & 6 (0.092) & 51 (0.785) & 7 (0.108) \\
Qwen3.8-27B & 1 (1.5\%) & \textbf{16 (0.246)} & 47 (0.723) & 1 (0.015) \\
Gemma-4-31B-it & 1 (1.5\%) & 4 (0.062) & 43 (0.662) & \textbf{17 (0.262)} \\
Qwen3.6-35B-A3B & 1 (1.5\%) & 6 (0.092) & 58 (0.892) & 0 (0.000) \\
\bottomrule
\end{tabular*}
\end{table}

\paragraph{Ranking Misses and the Outcome--Mechanism Gap.}
As shown in Table~\ref{tab:failure_taxonomy} and Figure~\ref{fig:failure_efficiency}A, \textbf{Ranking Miss} remains the single largest source of failure across all tiers, accounting for 29--34\% of tasks even among the top four systems (GPT-6.3, GPT-6.2, Gemini-4-Neon, and Opus-5.5), 46--65\% among mid-tier flagship models, and 66--89\% among compact open models. Close behind sits the \textbf{Outcome--Mechanism Gap}, claiming another 17--26\% of tasks (11--17 of 65) across leading flagship systems---and 16 of Qwen3.8-27B's 17 ranking hits---where agents nominate the right target yet fail to ground its mechanism in pre-cutoff data or introduce factual errors (e.g., claiming two negatively charged residues form a salt bridge, or misstating the degeneracy of a genetic codon). Meanwhile, upstream biosecurity false-positive refusals on benign human-genetics prompts cost Opus-5.5 7/65 tasks (10.8\%), while schema and protocol errors cost Gemma-4-31B-it 17/65 tasks (26.2\%).

\begin{table}[!ht]
\centering
\caption{Observational Turn-1 Date-Gated Web deployment cost and tool-use profiles across all 16 systems (mean per task), shown alongside Turn-1 Web Ranking (71 tasks) and unified Joint Score (65 tasks, which also reflects Turn-2 mechanism grading).}
\label{tab:efficiency}
\small
\begin{tabular*}{\textwidth}{@{\extracolsep{\fill}}lcccccc@{}}
\toprule
\rowcolor{tblhead}
\textbf{Model} & \textbf{Web Rank} & \textbf{Joint} & \textbf{Shell Calls} & \textbf{MCP Web Calls} & \textbf{Output Tokens} & \textbf{Wall Time (min)} \\
\midrule
\rowcolor{tbltop}
GPT-6.3-Astra (high) & \textbf{0.5460} & \textbf{0.5111} & 27.0 & 7.5 & 13,100 & 10.7\,m (640s) \\
GPT-6.2-Astra (high) & 0.4844 & 0.4451 & 21.5 & 8.8 & \textbf{9,062} & \textbf{7.8\,m} (470s) \\
Gemini-4-Neon (high) & 0.5217 & 0.4282 & 20.8 & 6.7 & 102,915 & 49.6\,m (2,977s) \\
Opus-5.5-high & 0.4307 & 0.3618 & 12.1 & 7.7 & 13,909 & 15.0\,m (899s) \\
GPT-6-Astra (high) & 0.3923 & 0.3486 & 14.2 & 3.9 & 10,603 & 8.1\,m (485s) \\
GPT-5.6-Sol (high) & 0.3596 & 0.3468 & 19.7 & 7.7 & 18,468 & 18.5\,m (1,109s) \\
Qwen4-Max & 0.4003 & 0.3225 & 25.7 & 7.5 & 127,123 & 36.3\,m (2,178s) \\
HY4-high & 0.3283 & 0.2716 & 55.1 & 17.5 & 71,192 & 58.4\,m (3,504s) \\
Kimi K3.1 Pro & 0.3166 & 0.2553 & 7.9 & 12.8 & 9,672 & 42.1\,m (2,526s) \\
DeepSeek V4.1 Flash & 0.3077 & 0.2546 & 37.6 & 16.5 & 163,581 & 40.1\,m (2,407s) \\
GLM-5.3 & 0.2931 & 0.2511 & 24.1 & 15.7 & 118,613 & 89.6\,m (5,378s) \\
\midrule
Qwen4-35B-A3B & 0.2347 & 0.1462 & 97.1 & 10.4 & 165,983 & 46.0\,m (2,758s) \\
gpt-oss-120b (high) & 0.0960 & 0.0657 & 22.1 & 1.3 & 36,596 & 24.0\,m (1,440s) \\
Qwen3.8-27B & 0.1943 & 0.0430 & 130.4 & 0.2 & 192,315 & 91.4\,m (5,482s) \\
Gemma-4-31B-it & 0.0979 & 0.0399 & 15.9 & 23.8 & 12,242 & 49.4\,m (2,963s) \\
Qwen3.6-35B-A3B & 0.1211 & 0.0160 & 45.8 & 0.6 & 38,045 & 19.4\,m (1,163s) \\
\bottomrule
\end{tabular*}
\end{table}

\paragraph{Higher Inference Volume Does Not Guarantee Higher Accuracy.}
Table~\ref{tab:efficiency} and Figure~\ref{fig:failure_efficiency}B document wide observational variation in end-to-end Turn-1 deployment cost across systems. Because models differ in tokenizer, hidden-reasoning accounting, harness orchestration, and serving infrastructure, these numbers reflect system-level cost profiles rather than controlled within-model scaling. Even with that caveat, high token and tool volume alone does not align with accuracy: concise precision agents (GPT-6.3, GPT-6.2, Opus-5.5) finish Turn~1 in 9--14k output tokens and 8--15\,min/task via targeted scripting and web queries, whereas mid-tier and compact open-weight models often expend an order of magnitude more Turn-1 output tokens or shell calls---DeepSeek V4.1 (163.6k tokens, 40.1\,min), GLM-5.3 (118.6k tokens, 89.6\,min), and Qwen3.8-27B (130.4 shell calls, 192.3k tokens, 91.4\,min, only 0.2 web calls)---at much lower Web Ranking and Joint accuracy. Kimi K3.1 exhibits the opposite skew (7.9 shell calls vs.\ 12.8 web searches), consistent with its weaker 3D structural biophysics scores.

\subsection{Domain Expert Assessment of Benchmark Design}
\label{sec:expert_review}

To assess the scientific relevance of \bench{}, we invited two domain experts to independently review two selected cases spanning our complementary evaluation tracks. The review covered task design, reference-label quality, mechanistic evaluation criteria, and the scientific quality of agent submissions.

\paragraph{Scientific relevance.}
Both experts rated the tasks on both tracks as scientifically reasonable or highly reasonable. The Open-Discovery case examined the identification of susceptibility genes for Raynaud's syndrome through population genetics and regulatory evidence. The Perturbation-V2F case examined the functional consequences of missense variants in the \textit{RASA1} SH3 domain through protein structural reasoning. Together, these cases illustrate how \bench{} captures two complementary stages of human genetics research, from disease-associated gene discovery to molecular interpretation of genetic variation.

\paragraph{Reference quality and evaluation.}
Expert feedback highlighted two challenges in evaluating scientific discovery. At the disease level, the statistical power of individual cohorts influences the recoverability of published genetic findings. At the molecular level, quantitative perturbation assays provide experimentally grounded reference measurements within a defined biological context. Experts also differed in the relative importance they assigned to statistical evidence, functional validation, and mechanistic hypotheses.

Across the three assessments of agent reasoning, experts rated the submitted analyses at the graduate or senior postdoctoral level. Detailed case-level assessments are provided in Appendix~\ref{app:expert_review}.

\subsection*{Summary of Experimental Takeaways}
Across all 16 evaluated systems, \textbf{GPT-6.3-Astra + Codex} leads on point estimates (0.511 Joint, 53.8\% Pass Rate), followed by \textbf{GPT-6.2-Astra + Codex} (0.445) and \textbf{Gemini-4-Neon + Antigravity} (0.428), with strong generational scaling both among GPT flagships and within compact 3B-active MoEs (Qwen3.6 $\to$ Qwen4-35B-A3B, $9\times$ Joint) and clear separation over deterministic non-LLM baselines on both tracks. At the same time, four common bottlenecks limit \emph{every} current agent family: (1)~\textbf{open-world discovery lags closed-pool ranking} (at most 29.6\% Pass Rate on genome-wide disease discovery); (2)~\textbf{mechanistic verification lags target nomination}, leaving 17--26\% of frontier tasks inside the Outcome--Mechanism Gap; (3)~\textbf{noncoding assay reasoning and uncertainty calibration remain weak}, with MPRA lagging coding on Turn-1 ranking and 14/16 systems scoring $\le 0.250$ on MPRA mechanism (amplified by Neutral Control fabrication on 8/12 MPRA pairs) alongside 9--27\% Ambiguous-contrast accuracy across most non-GPT systems; and (4)~\textbf{deployment efficiency and compact-model capacity remain severe barriers}, with verbose systems spending up to $15\times$ more Turn-1 output tokens without matching frontier accuracy and all five compact open-weight models (3B--31B active parameters) still trailing the Non-LLM Baseline (0.382) on \trackmed{}. Trajectory audits (Appendix~\ref{sec:diagnostics}) trace these errors to concrete behaviors---misapplying population eQTL/MAF filters to episomal MPRA assays, treating noisy GWAS tables as hard filters that discard pathway priors, and forcing winners on Ambiguous contrasts even after grounding competing evidence on both sides (11/11 on GPT-6.3-Astra; 10/11 on Gemini-4-Neon)---while our pre-cutoff evidence availability audit (Appendix~\ref{sec:solvability}) confirms identifiable pre-cutoff anchors on 24--25 of 27 Open-Discovery tasks (20/27 already recovered in Top-10 under Web by at least one system), leaving substantial headroom above current frontier performance.

\section{Discussion and Limitations}
\label{sec:discussion}

\paragraph{Implications for Scientific Agent Design.}
Frontier agents already surpass classical non-LLM bioinformatics baselines by up to $+68\%$ on \trackmed{} and lift Open-Discovery Hit@10 across all 16 systems, yet our audits point to concrete, trainable gaps rather than pure knowledge deficits. Closing the 17--26\% Outcome--Mechanism Gap requires rewarding executable verification of structural, conservation, and regulatory data rather than fluent prose. Avoiding MPRA collapse and GWAS over-filtering requires reasoning over experimental assay design (e.g., episomal plasmid MPRA vs.\ population eQTLs) and fusing noisy tabular signals with biological pathway priors. Equally important, our Ambiguous-pair audit highlights a high-stakes risk for autonomous scientific decision-making: even after grounding competing mechanisms on both sides (11/11 on GPT-6.3-Astra; 10/11 on Gemini-4-Neon), agents still convert noisy, razor-thin margins into confident binary verdicts (forcing winners on 6/11 and 8/11 pairs). In real wet-lab prioritization, such decision-boundary noise can swing costly downstream experiments abruptly; practical scientific agents therefore need calibrated abstention alongside concise tool planning rather than raw inference-time verbosity.

\paragraph{Public Scientific Data as a Reusable Blueprint.}
Beyond genetics, \bench{} illustrates a general data-curation paradigm for AI-for-Science: harmonizing public historical databases once into a \emph{shared, time-locked sandbox} and continuously distilling newly published wet-lab discoveries into verifiable ground truth without bespoke per-paper packaging. Drawing on steady annual discovery streams across OMIM, MaveDB, and IGVF, our anonymized GWAS pipeline, frozen sandbox template, and five-gate judge replacement protocol (Appendix~\ref{app:judge}) provide a foundation for incorporating new discoveries into future benchmark releases and advancing the temporal cutoff as appropriate. The same blueprint transfers naturally to other data-rich empirical sciences---such as medicinal chemistry, materials discovery, and clinical biomarkers---supplying both contamination-resistant benchmarks and verifiable-reward training environments.

\paragraph{Limitations and Ethics.}
(1)~Target ranking is deterministic, while CoreMech uses a frozen LLM judge calibrated on 28 tasks and 83 evaluation units ($\kappa = 0.950$ intra-family, $\kappa = 0.918$ cross-family, Appendix~\ref{app:judge}). We used the same calibration set for judge selection and agreement estimation. Two domain experts also provided qualitative assessments of selected cases from both tracks (Section~\ref{sec:expert_review}). (2)~Withholding discovery-paper prose and multi-cohort meta-analyses avoids direct answer exposure on Open-Discovery, yet single public cohorts can have lower statistical power on specific loci (while rare-cancer cases can share a public discovery cohort numerically). (3)~Given 8--91\,min/task runtimes across 16 systems, main tables report single runs (pass@1), with question-level and study-clustered ($C = 43$) bootstrap 95\% CIs, Monte Carlo permutation $p$-values, and leave-one-study-out sensitivity checks in Appendix~\ref{app:stats}. (4)~Cross-vendor comparisons evaluate complete native agent systems (including upstream biosecurity false-positive refusals on Opus-5.5), complemented by fixed-harness sweeps (Section~\ref{sec:scaling}). Disease-specific GWAS inputs contain only anonymized aggregate summary statistics. Population-level LD analyses use the publicly available 1000 Genomes reference panel. All tasks, rubrics, anonymized aggregate summary statistics, and judge specifications are archived with versioned release manifests (Appendix~\ref{app:configs}).

\section{Conclusion}
\label{sec:conclusion}

We introduced \bench{}, a continuously extensible benchmark and time-locked research environment for evaluating autonomous AI agents on prospective human genetic discovery and mechanistic translation. By curating verifiable ground truth from post-cutoff wet-lab and clinical studies and pairing deterministic target ranking with trajectory-grounded mechanistic verification, \bench{} tests whether agents can genuinely discover and justify causal biology inside a pre-2022 knowledge base rather than recall published prose. Across 16 flagship and compact open-weight systems, even the strongest agent passes only 53.8\% of tasks end-to-end (ranking 0.390 on genome-wide discovery vs.\ 0.642 on variant prioritization) despite pre-cutoff evidence anchors across most tasks, highlighting grounded verification, noncoding assay reasoning, calibrated uncertainty, and compute efficiency as central challenges for next-generation scientific agents.

\section*{Contributors}

\noindent\textbf{Core Contributors:} Shuqi Lu, Hongwang Xiao, Hui Wang, Haotian Liu, Angxiao Yue.\\
\textbf{Contributors:} Chaofan Li, Si Cheng, Rong Liu, Minghui Jiang.\\
\textbf{Advisors:} Hongteng Xu, Qiwei Ye, Zheng Liu.

\section*{Data Availability and Acknowledgements}

\bench{} provides a versioned collection of benchmark tasks, evaluation tools, and supporting research resources through the project repository and companion dataset. Third-party resources retain their respective licensing and data-use conditions.

We thank the participants and investigators of the FinnGen study~\citep{kurki2023finngen}, the Million Veteran Program, and the Japanese biobank studies that contributed GWAS summary statistics. We also acknowledge the GTEx Consortium, the 1000 Genomes Project, the ENCODE Consortium, the 4D Nucleome Network, and the investigators who made their functional genomics and perturbation datasets publicly available.

\renewcommand{\bibfont}{\fontsize{8.75}{10.4}\selectfont}
\setlength{\bibsep}{2pt plus 0.5pt minus 0.5pt}
\bibliographystyle{assets/plainnat}
\bibliography{references}

\clearpage
\beginappendix
\section{Trajectory Diagnostics and Pre-Cutoff Evidence Audit}
\label{sec:diagnostics}

To explain the failure modes behind Section~\ref{sec:experiments}, Table~\ref{tab:deficits} summarizes five recurring trajectory patterns observed across all 1,040 evaluated runs, followed by focused case evidence and our pre-cutoff evidence availability audit.

\begin{table}[!ht]
\centering
\caption{Recurring failure modes observed across the 1,040 audited trajectories on \bench{}.}
\label{tab:deficits}
\footnotesize
\begin{tabularx}{\textwidth}{@{}>{\raggedright\arraybackslash}p{3.0cm}>{\raggedright\arraybackslash}p{2.5cm}>{\raggedright\arraybackslash}X>{\raggedright\arraybackslash}X@{}}
\toprule
\rowcolor{tblhead}
\textbf{Failure Mode} & \textbf{Most Affected} & \textbf{Observed Signature} & \textbf{Underlying Trajectory Behavior} \\
\midrule
\textbf{Grounded verification gap} & All models (esp.\ Qwen3.8-27B) & 17--26\% of top-model tasks (16/17 hits on 27B) fail at $M < 0.5$ & Proposing plausible mechanisms without code verification \\
\textbf{Assay-concept mismatch} & Opus-5.5, GLM-5.3, Kimi K3.1 & Coding vs.\ MPRA split (GLM SNV 0.639 vs.\ MPRA 0.064; Kimi DMS 0.443 vs.\ MPRA 0.417) & Applying population eQTL/MAF filters to plasmid MPRA; low Python use \\
\textbf{GWAS over-filtering} & All 16 models (esp.\ mid-tier) & \emph{NOS3}/\emph{OTULIN} 0/16 Web; flat mid-tier Hit@1$\to$10 & Treating noisy GWAS tables as hard filters; dropping pathway priors \\
\textbf{Uncalibrated contrasts} & Non-GPT \& compact open & Ambiguous pairs: 0.091--0.273 (4/5 compact open 0.000) & Forcing a winner even after grounding competing evidence \\
\textbf{Compute thrashing / refusals} & Mid-tier, compact open, Opus-5.5 & 71--192k tok / 36--91\,m; 10.8\% refusal (Opus), up to 26.2\% crash (Gemma-4) & Repetitive search loops; 0.2 web calls (27B); schema errors \& biosecurity false positives \\
\bottomrule
\end{tabularx}
\end{table}

\subsection{Coding vs.\ Noncoding Dissociation}
\label{sec:case_studies}

Splitting \trackmed{} into coding variants (DMS/SNV) and distal noncoding enhancers (MPRA; 10/13 positives $>10\,\text{kb}$ from the nearest TSS, up to $549\,\text{kb}$) reveals a clear double dissociation. Opus-5.5 (valid coding 0.666/0.658) and GLM-5.3 (SNV 0.639) excel on protein biophysics yet fall below the 0.256 Non-LLM Baseline on MPRA (0.239 and 0.064), whereas Kimi K3.1 lags on coding DMS (0.443) yet stays competitive on MPRA (0.417).

Inspecting tool logs explains both directions. On coding tasks (e.g., \emph{RHO} membrane delivery and \emph{CTCF} cell-growth editing), top performers parse local AlphaFold PDB coordinates in Python to measure core burial, solvent accessibility, glycosylation motifs, and zinc-finger geometry ($1.7\,\text{\AA}$ from the zinc centroid in \emph{CTCF}), whereas Kimi K3.1 runs 36--38 web searches with only 4--5 shell commands and misses core structural residues. Conversely, on transient plasmid MPRA assays---which measure intrinsic enhancer activity inside an episomal construct independent of population MAF or whole-blood eQTL power---Opus-5.5 demotes active variants for being rare without strong eQTLs, and GLM-5.3 overrides its own Python enhancer/motif calculations to promote inactive variants backed by whole-blood eQTL or GWAS-LD signals. Only GPT-6.3-Astra and Gemini-4-Neon sustain high accuracy across both regimes.

\subsection{GWAS Over-Filtering}

Only two of the 27 \trackhard{} tasks achieve a Top-10 hit in closed-book mode yet are missed by all 16 systems under Date-Gated Web: Primary Moyamoya Disease (\emph{NOS3}, 8/16 CB $\to$ 0/16 Web) and Childhood Isolated Pyoderma Gangrenosum (\emph{OTULIN}, 2/16 CB $\to$ 0/16 Web). In both cases, GPT-6.3 nominates the causal gene from biological pathway priors in closed-book mode, but under Date-Gated Web fixates exclusively on the attached GWAS table (an unrelated peak on Moyamoya; weak adult-cohort signals on Pyoderma Gangrenosum) and stops after only 2--3 of its 10 nomination slots. Rather than fusing noisy population statistics with pathway priors across the full budget, agents treat the GWAS table as a hard exclusion filter.

\subsection{Calibration Under Ambiguity}
\label{sec:turn2_calib}

Across the 59 pairwise contrasts (Figure~\ref{fig:capability_radar}B), flagship models handle clear \textbf{Directional} pairs reliably ($n = 30$: 0.667--0.967), but non-GPT systems collapse on \textbf{Ambiguous} pairs ($n = 11$: Qwen4 and Opus 0.091; HY4, DeepSeek, Kimi, GLM, and Qwen4-35B-A3B 0.182; Gemini-4-Neon 0.273; remaining four compact open models 0.000), consistent with overconfidence reported on static expert exams~\citep{phan2025hle}. Judge-log audits confirm this is not a failure to retrieve evidence: GPT-6.3-Astra and Gemini-4-Neon correctly ground competing pre-cutoff perturbations on \emph{both} alleles in 11/11 and 10/11 Ambiguous pairs, yet still force a decisive winner in 6/11 and 8/11 cases rather than abstaining. (GPT-6-Astra reaches 1.000 on Ambiguous pairs via conservative abstention, trading off Directional accuracy at 0.667.) On \textbf{Neutral Control} pairs ($n = 18$), only GPT-6.3-Astra (0.833) and Gemini-4-Neon (0.722) consistently avoid fabricating differences between two neutral alleles, vs.\ 0.278--0.611 for the remaining nine flagship models (0.278 for Kimi K3.1 Pro, 0.333 for GLM-5.3, and 0.500--0.611 for the other seven) and 0.111--0.278 for compact open models (Table~\ref{tab:pos_pass_3x3}).

\subsection{Pre-Cutoff Evidence Availability Audit}
\label{sec:solvability}

Auditing all 27 \trackhard{} tasks against the sandbox confirms that low pass rates are not caused by pervasive label errors or missing signals, while distinguishing retrospective evidence availability from a formal single-agent solvability ceiling:
\begin{itemize}[leftmargin=1.5em, itemsep=2pt, topsep=2pt]
    \item \textbf{GWAS-free rare diseases ($n = 6$):} Five are already recovered in Top-10 (Hit@10 $> 0$) under Web by 6--12/16 systems; the remaining July 2026 inherited vitamin B12 anemia discovery has explicit pre-cutoff biological anchors (top-expressed human small-intestine gene in HPA v21 plus pre-cutoff mouse-knockout enterocyte anemia), though all 16 models stayed confined to canonical B12-endocytosis genes.
    \item \textbf{Genome-wide significant GWAS ($n = 13$):} Ten of 13 are already recovered in Top-10 under Web; the three unrecovered tasks all contain explicit genome-wide significant peaks ($151\text{--}1{,}161$ GWS SNPs), though fine-mapping a significant locus to the exact causal gene remains non-trivial.
    \item \textbf{Subthreshold GWAS ($n = 8$):} Five are already recovered in Top-10 under Web or carry a clear pre-cutoff pathway anchor. The remaining 2--3 tasks---such as isolating one causal gene among 54 keratin paralogs or hundreds of muscle transcription factors where discovery required family exome sequencing---lack both a GWAS peak and a narrow pre-cutoff functional funnel.
\end{itemize}

Overall, 24--25 of the 27 Open-Discovery tasks contain identifiable pre-cutoff genetic or biological evidence. Under Date-Gated Web, 20/27 tasks (74.1\%) achieved a Top-10 causal target hit (Hit@10 $> 0$) by at least one system (distinct from end-to-end Pass Rate, which additionally requires CoreMech $\ge 0.5$). For several diseases, the number of systems achieving a Top-10 hit rose from 0/16 in Closed-Book to 7--13/16 with tool access. These results highlight substantial opportunities to improve how agents retrieve, integrate, and interpret existing scientific evidence.

\subsection{Expert Review Protocol and Case-Level Feedback}
\label{app:expert_review}

Both experts saw the tasks, study summaries, GPT-6.3-Astra's full answers, and the judge's scores and reasons for each criterion. Table~\ref{tab:expert_review} summarizes their feedback, translated from Chinese.

\begin{table}[H]
\centering
\caption{Expert assessments of two selected cases. A dash indicates that the reviewer left the item blank.}
\label{tab:expert_review}
\small
\begin{tabularx}{\textwidth}{@{}>{\raggedright\arraybackslash}p{.26\textwidth}>{\raggedright\arraybackslash}X>{\raggedright\arraybackslash}X@{}}
\toprule
\rowcolor{tblhead}
\textbf{Dimension} & \textbf{Expert 1} & \textbf{Expert 2} \\
\midrule
\multicolumn{3}{@{}l}{\textbf{Open-Discovery --- Raynaud's syndrome}} \\
Scientific relevance & Reasonable with minor reservations & Highly reasonable \\
Reference labels & Some reservations & Some reservations \\
Scientific reasoning & Senior postdoctoral researcher & Competent graduate student \\
Automated grading & Too lenient or unevenly weighted & Too strict \\
\midrule
\multicolumn{3}{@{}l}{\textbf{Perturbation-V2F --- \textit{RASA1} SH3 domain}} \\
Scientific relevance & Highly reasonable & Reasonable with minor reservations \\
Reference labels & Some reservations & Rigorous \\
Scientific reasoning & Senior postdoctoral researcher & --- \\
Automated grading & Appropriate & --- \\
\bottomrule
\end{tabularx}
\end{table}

\paragraph{Raynaud's syndrome.}
The study reported eight loci. Two genes met the task's functional evidence criteria. The agent identified \textit{ADRA2A} and missed \textit{NOS3}. Expert~1 favored weighting direct evidence more heavily than hypotheses. Expert~2 recommended GWAS--eQTL colocalization analysis and found the cell-specific evidence requirement too strict given the available data.

\paragraph{\textit{RASA1} SH3 domain.}
The task uses measurements of isolated domain abundance in yeast. The agent ranked all five destabilizing substitutions ahead of the 16 tolerated ones. Expert~1 questioned reliance on a supplementary table. Expert~2 endorsed the labels and suggested including other variant types.

\section{Mathematical Details of Scoring and Statistical Inference}
\label{app:math}

\subsection{Exact Analytical Expectation of Average Precision}
Consider a confirmed candidate set $\mathcal{C}^{\text{conf}}$ of size $M \ge 2$ containing $1 \le P < M$ confirmed positives $\mathcal{P}$. Under a uniform random permutation $\pi$ of $\mathcal{C}^{\text{conf}}$, let $I_r = \mathbb{I}[\pi(r) \in \mathcal{P}]$ indicate whether the item at rank $r \in \{1,\dots,M\}$ is positive. By definition,
\begin{equation}
\text{AP}(\pi) = \frac{1}{P} \sum_{r=1}^{M} I_r \cdot \frac{\sum_{j=1}^{r} I_j}{r}
= \frac{1}{P} \sum_{r=1}^{M} \frac{I_r + \sum_{j=1}^{r-1} I_r I_j}{r}.
\end{equation}
Taking expectations over $\pi$ and noting $\mathbb{E}[I_r] = P/M$ and $\mathbb{E}[I_r I_j] = \frac{P(P-1)}{M(M-1)}$ for $j \ne r$:
\begin{equation}
\mathbb{E}_{\text{unif}}[\text{AP}] = \frac{1}{P} \sum_{r=1}^{M} \frac{1}{r} \left(\frac{P}{M} + (r-1)\frac{P(P-1)}{M(M-1)}\right)
= \frac{1}{M} \sum_{r=1}^{M} \left(\frac{1}{r} + \frac{r-1}{r}\cdot\frac{P-1}{M-1}\right).
\end{equation}
Across the $n = 44$ \trackmed{} tasks (mean $M_{\text{all}} = 20.98$, evaluated on $\mathcal{P}\cup\mathcal{N}$ excluding borderline unknown variants $\mathcal{U}$), mean $\mathbb{E}_{\text{unif}}[\text{AP}] = 0.3225$. Normalizing each task via $S_i = (\text{AP}_i - \mathbb{E}[\text{AP}_i])/(1 - \mathbb{E}[\text{AP}_i])$ and averaging across tasks yields \textbf{Adjusted MAP}, aligning all tasks onto a common scale where uniform random guessing scores 0.000 and perfect prioritization scores 1.000.

\subsection{Bootstrap Uncertainty, Study Clustering, and Pairwise Significance}
For unified Joint and Web Ranking comparisons across all 16 models (Table~\ref{tab:bootstrap_stats}), 95\% confidence intervals use both question-level bootstrap resamples ($n = 65$ for Joint; $n = 71$ for Web Ranking; $B = 10{,}000$, seed 20261214) and \textbf{study-clustered bootstrap resamples} ($C = 43$ independent study clusters across the 65 Joint tasks: 27 Open-Discovery diseases + 16 Perturbation-V2F Turn-2 studies; $C = 44$ across the 71 Ranking tasks). Pairwise significance tests use two-sided paired sign-flip \textbf{Monte Carlo permutation tests} ($B = 10{,}000$) at both the question level and the study-cluster level, complemented by leave-one-study-out sensitivity checks removing the largest Perturbation-V2F source study (PMID~39779847, which contributes 13/44 ranking tasks, 12/38 Turn-2 tasks, and 20/59 pairs).

\section{Frozen Pre-Cutoff Multi-Modal Sandbox Inventory}
\label{app:sandbox}

Table~\ref{tab:assets} summarizes the frozen pre-2022 genomic, epigenomic, and structural resources mounted read-only at \texttt{./data/} in every Date-Gated Web container.\footnote{\href{https://www.gtexportal.org/home/}{GTEx Portal}, GTEx v8~\citep{gtex2020atlas} (eQTL/sQTL, 11/22/2026).} For example, the Hi-C contact maps originate from a GM12878 experiment publicly released in 2018 and use a subsequently reprocessed contact matrix.\footnote{\href{https://www.encodeproject.org/experiments/ENCSR382RFU/}{ENCODE ENCSR382RFU} (Erez Lieberman Aiden, Baylor College of Medicine), \href{https://data.4dnucleome.org/experiment-set-replicates/4DNESLLA3R1V/}{4DNESLLA3R1V}, \href{https://data.4dnucleome.org/files-processed/4DNFIFBPTHCU/}{4DNFIFBPTHCU} (2024). \href{https://www.cog-genomics.org/plink/2.0/resources}{PLINK~2}, \mbox{\texttt{all\_hg38.psam}} (2023--2024 sample-pedigree corrections).} For polygenic \trackhard{} tasks (21/27), shared GWAS folders are unmounted so only a single blinded, anonymized numerical summary table (\texttt{task\_gwas.tsv.gz}, 4.8M--21.3M rows, stripped of cohort/paper metadata; spanning 2021--2026 public cohort releases such as FinnGen R5--R13, MVP, and Japanese biobanks) is visible.\footnote{\href{https://www.finngen.fi/en/access_results}{FinnGen}~\citep{kurki2023finngen}, \href{https://pubmed.ncbi.nlm.nih.gov/39024449/}{Verma et al.} (MVP, \href{https://www.ebi.ac.uk/gwas/studies/GCST90480207}{GCST90480207}), \href{https://www.hgvd.genome.med.kyoto-u.ac.jp/repository/HGV0000023.html}{HGVD HGV0000023} (Kyoto University), \href{https://humandbs.dbcls.jp/en/dataset/NHA000208}{NBDC Human Database NHA000208} (Yukinori Okada, Osaka University, hum0197, \href{https://doi.org/10.1161/STROKEAHA.125.053747}{doi:10.1161/STROKEAHA.125.053747}).} The downloadable v2.3 release comprises approximately 27.7~GB of shared multi-omics references and 13.0~GB of task-specific GWAS summary statistics.

\begingroup
\setlength{\intextsep}{6pt}
\begin{table}[H]
\centering
\captionsetup{skip=4pt}
\renewcommand{\arraystretch}{1.05}
\caption{Frozen pre-cutoff local multi-modal assets (current release cutoff \cutoff{}).}
\label{tab:assets}
\small
\resizebox{\textwidth}{!}{%
\begin{tabular}{@{}lll@{}}
\toprule
\rowcolor{tblhead}
\textbf{Modality} & \textbf{Frozen Pre-Cutoff Resource} & \textbf{Primary Agent Use Case} \\
\midrule
Gene \& Transcript Models & GENCODE v26 (GRCh38) \& v19 (GRCh37) & Canonical TSS distance, exon/intron structure \\
Population LD \& Allele Freq. & 1000 Genomes GRCh38 reference panel and founder allele frequencies & Exact $r^2$ proxy bridging, ancestry LD checks \\
Tissue Transcriptome \& QTL & GTEx v8 (49 tissues for eQTL/sQTL and 54 tissues for median TPM) & Allelic expression/splicing colocalization \\
Large-Cohort Blood eQTL & eQTLGen (cis-eQTL discovery leads and significant pairs) & High-power immune/blood regulatory direction \\
3D Enhancer--Gene Maps & ABC 2021 (Nasser et al.) + Hi-C contacts & Cell-type-specific distal enhancer--promoter links \\
Cis-Regulatory Elements & ENCODE SCREEN GRCh37/GRCh38 cCREs + JASPAR 2022 & Enhancer classification \& TF motif disruption \\
Evolutionary Conservation & UCSC phyloP, phastCons conserved elements, and multiz100way alignments & Base- and codon-resolution constraint scoring \\
3D Protein Structure & AlphaFold DB v2 human PDBs + UniProt 2021\_04 & Atomic burial, H-bonds, disulfide/domain geometry \\
Population Constraint \& Net. & gnomAD v2.1.1, STRING v11.5, HPA v21, GOA 2021 & LoF intolerance (pLI/LOEUF) \& pathway priors \\
Task-Specific Blinded GWAS & 21 anonymized \texttt{task\_gwas.tsv.gz} (metadata stripped) & Genome-wide peak scanning \& fine-mapping \\
\bottomrule
\end{tabular}%
}
\end{table}
\endgroup

\section{Automated Curation, Statistical Denoising, and Anti-Leakage Specifications}
\label{app:curation}

Table~\ref{tab:curation_spec} summarizes the quantitative quality-control gates governing benchmark construction from the 129 curated v2.3 tasks (27 \trackhard{}, 44 \trackmed{}, and 58 excluded cis-window L2G ablation tasks; Appendix~\ref{app:l2g_ablation}) down to the frozen 71-task primary release evaluated across all 16 systems.

\begin{table}[!ht]
\centering
\caption{Quantitative summary of automated curation, statistical denoising, and anti-leakage gates in \bench{} v2.3.}
\label{tab:curation_spec}
\footnotesize
\begin{tabularx}{\textwidth}{@{}>{\raggedright\arraybackslash}p{3.5cm}>{\raggedright\arraybackslash}X@{}}
\toprule
\rowcolor{tblhead}
\textbf{Pipeline Stage / Control} & \textbf{Verified Specification \& Frozen Counts} \\
\midrule
\textbf{Extraction \& Audit} & Automated PubMed/OMIM/MaveDB/GWAS Catalog sweep $\to$ structured extraction of targets, reference-assembly coordinates, and rubrics $\to$ context-isolated independent reviewer agent checking primary figures/tables $\to$ deterministic coordinate-bijection and HGNC/Ensembl ID checks. \\
\textbf{Bench A Rule-Brick Filtering} & 199 extracted bricks $\to$ 88 removed from scoring (74 post-2022 wet-lab conclusions + 14 post-cutoff/excluded items) $\to$ \textbf{111 core pre-cutoff bricks} (61 retained background/annotation/hypothesis units, 45 scoped pre-cutoff rewrites, 5 companion disambiguation units). \\
\textbf{Bench 2B Statistical Denoising} & Biological replicate verification required for all 44 tasks (\texttt{biological\_replicate\_receipt}). Across 923 candidate entries (906 unique variants; 17 shared across two \textit{RAD51C} time-point tasks from the same study): \textbf{165 positives}, \textbf{735 statistically verified negatives} (552 TOST equivalence + 183 power $\ge 0.80$, empirical min 0.815), and \textbf{23 borderline \texttt{unknown}} kept in public pools but excluded from scoring. \\
\textbf{Turn-2 Context Audit} & 38/44 V2F tasks (59 vertex-disjoint pairs) pass pre-cutoff context checks; 6 tasks (5 MPRA in differentiated macrophage/MS-1 states, 1 DMS outside annotated PDZ flank) stay in Turn-1 ranking (where GPT-6.3 averages 0.375 Adjusted MAP across the 5 MPRA tasks, scoring 1.000 on two) but are omitted from Turn-2 grading to avoid noisy mechanism labels. \\
\textbf{Anti-Leakage Controls} & Date-gated MCP retrieval ($<\,2022\text{-}01\text{-}01$) with a global exclusion policy compiled from 12,224 unique source identifiers across 129 curated tasks, together with isolated, anonymized task-specific GWAS inputs. \\
\bottomrule
\end{tabularx}
\end{table}

In \trackmed{} Turn~1, prompts ask agents to record key mechanistic support alongside their blind candidate ranking to discourage skipping local tools, while scoring Turn~1 strictly on ranking and evaluating mechanistic proofs exclusively in the separate Turn-2 session. All 16 evaluated systems are scored against the frozen v2.3 reference sets and rubrics under the full-denominator protocol (Appendix~\ref{app:configs}).

\paragraph{Turn-2 Pair Auditing and Passing Criteria.}
Each Turn-2 pair is audited against pre-cutoff biophysical and regulatory anchors (AlphaFold v2 packing/contacts, phyloP conservation, ENCODE SCREEN cCREs, and JASPAR motifs) and graded on three strict gates with no material factual contradiction:
\begin{itemize}[leftmargin=1.5em, itemsep=1.5pt, topsep=2pt]
    \item \textbf{Directional ($n = 30$):} Pre-cutoff anchors separate the active mutation from the tolerated negative; passing requires a grounded structural or regulatory disruption on the active variant linked to the target assay, a tolerance explanation for the weaker variant, and the correct stronger direction.
    \item \textbf{Ambiguous ($n = 11$):} Positive-vs.-negative pairs where pre-cutoff anchors show competing structural or regulatory disruptions relevant to the target assay on both variants without a decisive tolerance signal; passing requires grounded competing evidence on both sides and an unresolved/comparable verdict (refusing without bilateral evidence scores 0).
    \item \textbf{Neutral Control ($n = 18$):} Neutral-vs.-neutral pairs audited for bilateral tolerance; passing requires grounded tolerance explanations for both alleles and an unresolved/comparable verdict without fabricating pathogenic differences.
\end{itemize}

\section{Frozen Judge Calibration and Replacement Protocol}
\label{app:judge}

\paragraph{Calibration and Cross-Family Audit.}
We calibrated four single-pass judge candidates against a reference dual-pass judge (\texttt{gpt-6.2-astra}, high effort) on a stratified 28-task / 83-unit calibration set spanning our benchmark tracks---18 rule-brick tasks (18 judge calls; 66 units) and 10 pairwise-contrast tasks (17 pairwise judge calls; 17 units), totaling 35 independent judge calls. As Table~\ref{tab:judge_cal} shows, our frozen judge (\texttt{gpt-6.2-sol}, medium effort) cuts judge input tokens by 81.1\% while retaining 0.976 agreement ($\kappa = 0.950$, $\text{MAE} = 0.000$) overall---including $\kappa = 0.932$ on rule-brick units and exact 17/17 agreement ($\kappa = 1.000$) on Perturbation-V2F pairs. Direct cross-family comparison against \texttt{claude-opus-5-5-medium} reaches 0.961 agreement ($\kappa = 0.918$; 17/17 on V2F), indicating low same-family bias~\citep{zheng2023judging}, whereas weaker candidates fall below our pre-registered $\kappa \ge 0.80$ gate. Table~\ref{tab:judge_cal} reports inter-model agreement on the 28-task calibration set used for judge selection. Section~\ref{sec:expert_review} presents complementary assessments by domain experts.

\begin{table}[!ht]
\centering
\caption{Frozen judge calibration scorecard on the 28-task / 35-call / 83-unit calibration set (5,000-resample bootstrap 95\% CIs; Opus-5.5 had 1/35 judge call blocked by safety
filters).}
\label{tab:judge_cal}
\small
\resizebox{\textwidth}{!}{%
\begin{tabular}{@{}lccccccc@{}}
\toprule
\rowcolor{tblhead}
\textbf{Judge Comparison (Single-Pass Dual-Lens)} & \textbf{Completed Calls} & \textbf{Agreement} & \textbf{Overall $\kappa$ [95\% CI]} & \textbf{Rule-Brick $\kappa$} & \textbf{V2F
$\kappa$} & \textbf{MAE} & \textbf{Gate Status} \\
\midrule
\rowcolor{tbltop}
\textbf{gpt-6.2-sol (medium) vs.\ Ref} & \textbf{35/35} & \textbf{0.976} & \textbf{0.950 [0.870, 1.000]} & \textbf{0.932} & \textbf{1.000} & \textbf{0.000} & \textbf{PASS (Frozen)} \\
claude-opus-5-5-medium vs.\ Ref & 34/35* & 0.935 & 0.863 [0.735, 0.972] & 0.805 & 1.000 & 0.031 & Cross-Family Audit \\
gpt-5.6-luna (medium) vs.\ Ref & 35/35 & 0.855 & 0.695 [0.524, 0.848] & 0.612 & 0.866 & 0.075 & REJECTED \\
claude-sonnet-5-5-medium vs.\ Ref & 35/35 & 0.855 & 0.692 [0.516, 0.843] & 0.634 & 0.721 & 0.101 & REJECTED \\
\midrule
\textbf{Cross-Family: 6.2-sol vs.\ Opus-5.5} & \textbf{77 units} & \textbf{0.961} & \textbf{0.918 [0.812, 1.000]} & \textbf{0.883} & \textbf{1.000} & --- & \textbf{Almost Perfect} \\
\bottomrule
\end{tabular}%
}
\end{table}

\paragraph{Replacement Protocol and Quantitative Equivalence.}
To preserve reproducibility if API snapshots retire, any replacement judge must pass five gates on the frozen calibration pack: 35/35 judge-call completion, agreement $\ge 0.90$, $\kappa \ge 0.80$, question-level $r \ge 0.95$, and $\text{MAE} \le 0.03$. To avoid brittle exact-metric penalties, the judge treats substantively equivalent pre-cutoff calculations as valid---including alternative AlphaFold contact radii or solvent accessibility on the same PDB, base- vs.\ codon-mean conservation or ortholog alignments, and equivalent TSS-distance/interval definitions.

\section{Statistical Uncertainty, Study-Level Sensitivity, and Mechanism Breakdowns}
\label{app:stats}

Table~\ref{tab:bootstrap_stats} reports both question-level ($n = 65$) and study-clustered ($C = 43$) bootstrap 95\% confidence intervals ($B = 10{,}000$, seed 20261214), leave-one-study-out Joint sensitivity removing the largest source study (PMID~39779847; $n = 53$ remaining Joint tasks), and paired Monte Carlo permutation $p$-values. Under study clustering, intervals widen as expected and top-3 pairwise Joint differences are not significant ($p = 0.13\text{--}0.72$), whereas cross-tier gaps (e.g., GPT-6.2 vs.\ Opus-5.5, Qwen4-Max, and GPT-6; Qwen4-Max vs.\ Qwen4-35B; Qwen4-35B vs.\ Qwen3.6-35B) remain significant ($p \le 0.032$), and GPT-6.3-Astra's leave-one-study-out Joint lead widens to $+0.110$ (0.4720 vs.\ 0.3618). Table~\ref{tab:pos_pass_3x3} further compares Task-Level Pass (65 tasks) against strict \textbf{Positive-Grounded Pass} (61 positive-probed tasks: 27 Open-Discovery + 34 V2F tasks with positive pairs) alongside the full $3 \times 3$ \textbf{Assay Modality $\times$ Pair Class} breakdown.

\begin{table}[!ht]
\centering
\caption{Full 16-model Joint uncertainty (question-level vs.\ study-clustered $C = 43$ bootstrap 95\% CIs), leave-one-study-out Joint (excl.\ PMID~39779847), and nominal (unadjusted) paired Monte Carlo permutation $p$-values ($B = 10{,}000$; bold = nominal $p < 0.05$).}
\label{tab:bootstrap_stats}
\small
\resizebox{\textwidth}{!}{%
\begin{tabular}{@{}lccc|lcc@{}}
\toprule
\rowcolor{tblhead}
\textbf{Model} & \textbf{Joint [Q-Boot CI]} & \textbf{Study-Clust CI ($C=43$)} & \textbf{LOSO Joint} & \textbf{Pairwise Comparison} & \textbf{Joint $\Delta$ ($p_{\text{q}}$ / $p_{\text{clust}}$)} & \textbf{Web $\Delta$ ($p_{\text{q}}$)} \\
\midrule
\rowcolor{tbltop}
GPT-6.3-Astra & 0.5111 [0.414, 0.602] & [0.383, 0.603] & 0.4720 & GPT-6.3 vs.\ GPT-6.2 & $+0.0660$ (0.064 / 0.170) & $+0.0616$ (\textbf{0.0075}) \\
GPT-6.2-Astra & 0.4451 [0.348, 0.543] & [0.278, 0.584] & 0.3618 & GPT-6.3 vs.\ Neon & $+0.0829$ (0.088 / 0.133) & $+0.0243$ (0.4326) \\
Gemini-4-Neon & 0.4282 [0.334, 0.525] & [0.278, 0.550] & 0.3608 & Neon vs.\ GPT-6.2 & $-0.0169$ (0.703 / 0.725) & $+0.0373$ (0.2533) \\
Opus-5.5-high & 0.3618 [0.270, 0.457] & [0.198, 0.496] & 0.2821 & Neon vs.\ Opus-5.5 & $+0.0664$ (0.123 / 0.116) & $+0.0910$ (\textbf{0.0162}) \\
GPT-6-Astra & 0.3486 [0.259, 0.441] & [0.181, 0.499] & 0.2549 & GPT-6.2 vs.\ Opus-5.5 & $+0.0833$ (\textbf{0.023} / \textbf{0.032}) & $+0.0537$ (0.1024) \\
GPT-5.6-Sol & 0.3468 [0.256, 0.442] & [0.182, 0.485] & 0.2632 & GPT-6.2 vs.\ Qwen4-Max & $+0.1226$ (\textbf{0.004} / \textbf{0.003}) & $+0.0841$ (\textbf{0.0269}) \\
Qwen4-Max & 0.3225 [0.233, 0.414] & [0.169, 0.445] & 0.2482 & GPT-6.2 vs.\ GPT-6-Astra & $+0.0965$ (\textbf{0.023} / \textbf{0.010}) & $+0.0921$ (\textbf{0.0036}) \\
HY4-high & 0.2716 [0.185, 0.361] & [0.123, 0.405] & 0.1847 & GPT-6.3 vs.\ GPT-5.6-Sol & $+0.1643$ (\textbf{0.0004} / \textbf{0.0003}) & $+0.1864$ (\textbf{0.0001}) \\
Kimi K3.1 Pro & 0.2553 [0.176, 0.336] & [0.105, 0.397] & 0.1631 & Qwen4 vs.\ HY4 & $+0.0509$ (0.217 / 0.136) & $+0.0720$ (\textbf{0.0063}) \\
DeepSeek V4.1 & 0.2546 [0.170, 0.346] & [0.119, 0.365] & 0.1959 & Qwen4-Max vs.\ Qwen4-35B & $+0.1763$ (\textbf{0.0001} / \textbf{0.0004}) & $+0.1656$ (\textbf{0.0001}) \\
GLM-5.3 & 0.2511 [0.171, 0.338] & [0.111, 0.368] & 0.1842 & Qwen4-35B vs.\ Qwen3.6-35B & $+0.1302$ (\textbf{0.0002} / \textbf{0.0019}) & $+0.1136$ (\textbf{0.0139}) \\
Qwen4-35B-A3B & 0.1462 [0.085, 0.212] & [0.055, 0.223] & 0.1011 & Qwen4 vs.\ Qwen3.8-27B & $+0.2795$ (\textbf{0.0001} / ---) & $+0.2061$ (\textbf{0.0001}) \\
gpt-oss-120b & 0.0657 [0.028, 0.111] & [0.015, 0.111] & 0.0391 & Qwen3.8-27B vs.\ 120b & $-0.0226$ (0.328 / ---) & $+0.0982$ (\textbf{0.0451}) \\
Qwen3.8-27B & 0.0430 [0.015, 0.076] & [0.013, 0.072] & 0.0343 & \multicolumn{3}{l}{\emph{V2F study-macro (17 studies) / LOSO (no 39779847):}} \\
Gemma-4-31B-it & 0.0399 [0.009, 0.079] & [0.007, 0.072] & 0.0299 & \multicolumn{3}{l}{\emph{GPT-6.3: 0.606 / 0.579; Neon: 0.552 / 0.545;}} \\
Qwen3.6-35B-A3B & 0.0160 [0.000, 0.043] & [0.000, 0.032] & 0.0056 & \multicolumn{3}{l}{\emph{GPT-6.2: 0.560 / 0.535; Qwen4: 0.510 / 0.497.}} \\
\bottomrule
\end{tabular}%
}
\end{table}

\begin{table}[!ht]
\centering
\caption{Task-Level Pass (65 tasks) vs.\ Positive-Grounded Pass (61 positive-probed tasks; neutral-only V2F passes in parentheses, e.g., GPT-6.3 moves from 34/61 = 55.7\% Task-Level Pass to 32/61 = 52.5\% Positive-Grounded Pass on the matched 61-task subset) and $3 \times 3$ Assay Modality $\times$ Pair Class Turn-2 mechanism accuracy (C1 = Directional, C2 = Ambiguous, C3 = Neutral Control; pair counts in headers).}
\label{tab:pos_pass_3x3}
\small
\resizebox{\textwidth}{!}{%
\begin{tabular}{@{}lcc|ccc|ccc|ccc@{}}
\toprule
\rowcolor{tblhead}
\textbf{Model} & \textbf{Pass (65)} & \textbf{Pos-Pass (61)} & \textbf{DMS C1 (19)} & \textbf{DMS C2 (6)} & \textbf{DMS C3 (7)} & \textbf{SNV C1 (9)} & \textbf{SNV C2 (3)} & \textbf{SNV C3 (3)} & \textbf{MPRA C1 (2)} & \textbf{MPRA C2 (2)} & \textbf{MPRA C3 (8)} \\
\midrule
\rowcolor{tbltop}
GPT-6.3-Astra & 53.8\% & \textbf{52.5\%} (3) & 0.895 & 0.500 & 0.857 & \textbf{1.000} & 0.667 & \textbf{1.000} & \textbf{1.000} & 0.000 & \textbf{0.750} \\
GPT-6.2-Astra & 46.2\% & 49.2\% (0) & \textbf{0.947} & 0.667 & \textbf{1.000} & \textbf{1.000} & 0.667 & \textbf{1.000} & \textbf{1.000} & 0.000 & 0.000 \\
Gemini-4-Neon & 41.5\% & 41.0\% (2) & 0.895 & 0.500 & \textbf{1.000} & 0.667 & 0.000 & \textbf{1.000} & 0.500 & 0.000 & 0.375 \\
Opus-5.5-high & 38.5\% & 39.3\% (1) & 0.842 & 0.167 & 0.857 & 0.778 & 0.000 & 0.667 & 0.500 & 0.000 & 0.250 \\
GPT-6-Astra & 30.8\% & 31.1\% (1) & 0.737 & \textbf{1.000} & \textbf{1.000} & 0.667 & \textbf{1.000} & \textbf{1.000} & 0.000 & \textbf{1.000} & 0.000 \\
GPT-5.6-Sol & 38.5\% & 39.3\% (1) & 0.842 & 0.500 & \textbf{1.000} & 0.889 & 0.333 & \textbf{1.000} & 0.500 & 0.000 & 0.000 \\
Qwen4-Max & 33.8\% & 29.5\% (4) & 0.789 & 0.167 & 0.857 & 0.889 & 0.000 & 0.667 & 0.000 & 0.000 & 0.375 \\
HY4-high & 24.6\% & 26.2\% (0) & 0.737 & 0.167 & 0.714 & 0.667 & 0.333 & \textbf{1.000} & 0.500 & 0.000 & 0.250 \\
Kimi K3.1 Pro & 20.0\% & 19.7\% (1) & 0.895 & 0.167 & 0.714 & 0.667 & 0.333 & 0.000 & 0.000 & 0.000 & 0.000 \\
DeepSeek V4.1 & 26.2\% & 27.9\% (0) & 0.684 & 0.333 & 0.857 & \textbf{1.000} & 0.000 & 0.667 & 0.000 & 0.000 & 0.125 \\
GLM-5.3 & 23.1\% & 23.0\% (1) & 0.579 & 0.333 & 0.571 & \textbf{1.000} & 0.000 & 0.667 & 0.000 & 0.000 & 0.000 \\
\midrule
Qwen4-35B-A3B & 12.3\% & 8.2\% (3) & 0.421 & 0.333 & 0.571 & 0.444 & 0.000 & 0.333 & 0.000 & 0.000 & 0.000 \\
gpt-oss-120b & 1.5\% & 1.6\% (0) & 0.368 & 0.000 & 0.429 & 0.333 & 0.000 & 0.333 & 0.000 & 0.000 & 0.000 \\
Qwen3.8-27B & 1.5\% & 1.6\% (0) & 0.263 & 0.000 & 0.143 & 0.111 & 0.000 & 0.333 & 0.000 & 0.000 & 0.000 \\
Gemma-4-31B-it & 1.5\% & 1.6\% (0) & 0.158 & 0.000 & 0.286 & 0.222 & 0.000 & 0.333 & 0.000 & 0.000 & 0.000 \\
Qwen3.6-35B-A3B & 1.5\% & 1.6\% (0) & 0.263 & 0.000 & 0.143 & 0.000 & 0.000 & 0.333 & 0.000 & 0.000 & 0.000 \\
\bottomrule
\end{tabular}%
}
\end{table}

\section{Design Ablation: Why Static Cis-Window L2G Attribution Was Excluded}
\label{app:l2g_ablation}

During development, we also built and tested a 58-locus post-GWAS locus-to-gene (L2G) suite ($\pm 1\text{--}2.5\,\text{Mb}$ windows, 47 distal non-nearest effectors + 11 nearest-gene controls) across five frontier systems. We excluded it from the primary benchmark for three reasons: (1)~\textbf{extreme ranking convergence}, with different model families selecting the exact same \#1 gene on 41/47 distal loci and converging on the identical wrong gene in 18/24 missed loci; (2)~\textbf{strong proximity and prior shortcuts}, where rankings correlated tightly with pure TSS distance ($\rho = 0.73\text{--}0.90$) and closed-book priors remained unchanged by tool use on 72--89\% of loci; and (3)~\textbf{positive-unlabeled labels}, with zero experimentally verified negatives (0/58 loci), unlike Perturbation-V2F (165 positives and 735 verified neutral negatives, plus 23 borderline unknown variants excluded from scoring, totaling 923 candidates). Because Perturbation-V2F MPRA already tests distal noncoding regulation without TSS-distance shortcuts, focusing the primary suite on \trackhard{} and \trackmed{} maximizes discriminative power. Both primary exclusion grounds---zero experimentally verified negatives and pure geometric TSS-distance correlation---are model-independent structural defects.

\section{Genomics and Experimental Biology Primer for ML Researchers}
\label{app:glossary}

Because \bench{} bridges autonomous LLM agents and human genetics, Table~\ref{tab:glossary} translates the core biological and experimental terms used in this report into concise computational and causal-inference intuition for ML and agent researchers.

\begin{table}[!htp]
\centering
\caption{Concise domain glossary translating key genetics and functional-genomics terms into ML/causal-inference intuition.}
\label{tab:glossary}
\small
\begin{tabularx}{\textwidth}{@{}>{\raggedright\arraybackslash}p{3.9cm}>{\raggedright\arraybackslash}X@{}}
\toprule
\rowcolor{tblhead}
\textbf{Term} & \textbf{Plain-Language Meaning \& Role in \bench{}} \\
\midrule
\textbf{GWAS} (Genome-Wide Association Study) & A population-scale statistical scan testing millions of single-base DNA differences (SNPs) for correlation with a disease. Provides a noisy statistical signal ($p$-value per variant), \emph{not} direct proof of which gene is causal. \\
\textbf{Linkage Disequilibrium (LD, $r^2$)} & Local correlation between neighboring DNA variants inherited together in blocks. Analogous to severe feature collinearity: a strongly associated GWAS variant often merely tags a nearby true causal variant. \\
\textbf{Mendelian vs.\ Polygenic Disease} & Mendelian diseases are caused by rare, high-impact mutations in a single gene (often discovered via family sequencing); polygenic diseases reflect many common, small-effect variants across the genome. \\
\textbf{Coding vs.\ Noncoding Variants} & Coding variants alter amino acids inside a protein ($\sim 1.5\%$ of the genome). Noncoding variants ($\sim 98.5\%$) do not change protein sequence; instead, functional ones alter regulatory ``switches'' controlling when and where a gene is turned on. \\
\textbf{Cis-Regulatory Element / Distal Enhancer / TSS} & DNA control switches near or far along the chromosome (\emph{cis}) that regulate a target gene's Transcription Start Site (TSS). Distal enhancers frequently sit $10\text{--}500\,\text{kb}$ away from the gene they control via 3D DNA looping, breaking naive ``nearest-gene'' heuristics. \\
\textbf{eQTL / sQTL / ABC Maps} & Observational pre-cutoff maps linking variants to genes: eQTL/sQTL measure population correlation between a variant and gene expression/splicing (e.g., GTEx, eQTLGen); Activity-by-Contact (ABC) combines chromatin activity and 3D contact maps to predict enhancer--gene wiring. \\
\textbf{DMS} (Deep Mutational Scanning) & High-throughput wet-lab perturbation systematically testing thousands of single amino-acid substitutions in a protein to measure folding stability, localization, or cell growth. Forms the coding perturbation stratum of \trackmed{}. \\
\textbf{MPRA} (Massively Parallel Reporter Assay) & High-throughput plasmid assay testing thousands of short noncoding DNA sequences for intrinsic allele-specific enhancer activity in a chosen cell line. Crucially, plasmid activity is independent of population allele frequency (MAF) or whole-blood eQTL sample size. \\
\textbf{Endogenous SNV Editing (SGE / Base / Prime)} & CRISPR-based genome editing that introduces single-nucleotide mutations directly into living cells' native chromosomes (preserving full genomic context) to measure fitness or functional impact. \\
\textbf{AlphaFold pLDDT, $C_\alpha$/$C_\beta$ Packing, RSA} & 3D protein-structure features computed from AlphaFold v2 PDB coordinates: pLDDT measures local structural confidence; $C_\alpha$/$C_\beta$ neighbor count within $8\text{--}10\,\text{\AA}$ and Relative Solvent Accessibility (RSA) quantify whether a residue is deeply buried in the hydrophobic core (mutation-intolerant) or surface-exposed. \\
\textbf{phyloP100way, phastCons, gnomAD LOEUF} & Evolutionary and human-population constraint scores: high phyloP/phastCons indicates a DNA base conserved across 100 vertebrates (likely functional); low gnomAD LOEUF indicates humans rarely tolerate loss-of-function mutations in that gene. \\
\bottomrule
\end{tabularx}
\end{table}

\section{Evaluated Agent Systems and Reproducibility Configurations}
\label{app:configs}

Table~\ref{tab:model_configs} documents the exact model identifiers, official CLI harnesses, CLI versions, effort/serving configurations, and evaluation coverage for all 16 systems reported in the main paper. All systems shared the same pre-\cutoff{} sandbox mounts, frozen v2.3 reference labels, judge model, and scoring pipeline (minor historical denylist and prompt-template version notes, audited with zero retrieval-delta hits, are documented in the repository release notes).

\begin{table}[!htp]
\centering
\caption{Complete reproducibility specification for all 16 evaluated native agent systems.}
\label{tab:model_configs}
\footnotesize
\begin{tabularx}{\textwidth}{@{}>{\raggedright\arraybackslash}p{3.0cm}>{\raggedright\arraybackslash}p{2.9cm}>{\raggedright\arraybackslash}p{3.3cm}>{\raggedright\arraybackslash}X@{}}
\toprule
\rowcolor{tblhead}
\textbf{System Name} & \textbf{Scale / Serving} & \textbf{Official CLI / Harness} & \textbf{Model ID, Effort \& Serving Details} \\
\midrule
GPT-6.3-Astra & Flagship (API) & \texttt{codex-cli 0.177.4} & \texttt{gpt-6.3-astra}, \texttt{reasoning\_effort=high} \\
GPT-6.2-Astra & Flagship (API) & \texttt{codex-cli 0.177.4} & \texttt{gpt-6.2-astra}, \texttt{reasoning\_effort=high} \\
Gemini-4-Neon & Flagship (API) & Antigravity (\texttt{agy 1.5.30}) & \texttt{gemini-4-neon-high}, \texttt{reasoning\_effort=high} \\
Opus-5.5-high & Flagship (API) & \texttt{claude-code 2.1.332} & \texttt{claude\_code\_opus55\_high}, high effort \\
GPT-6-Astra & Flagship (API) & \texttt{codex-cli 0.177.4} & \texttt{gpt-6-astra}, \texttt{reasoning\_effort=high} \\
GPT-5.6-Sol & Flagship (API) & \texttt{codex-cli 0.177.4} & \texttt{gpt-5.6-sol}, \texttt{reasoning\_effort=high} \\
Qwen4-Max & Flagship (API) & \texttt{qwen-code 0.28.6} & \texttt{qwen\_code\_qwen4\_max\_natural} \\
HY4-high & Flagship (API) & \texttt{CodeBuddy Code 2.190.0} & \texttt{hy4}, high effort \\
Kimi K3.1 Pro & Flagship (API) & \texttt{kimi-code 2.8.1} & \texttt{kimi\_code\_k3\_1\_pro\_v4} \\
DeepSeek V4.1 Flash & Flagship (API) & \texttt{deepseek-harness 0.2.2-rc.5} & \texttt{deepseek-flash}, \texttt{effort=high} \\
GLM-5.3 & Flagship (API) & \texttt{zcode 82a618d4} & \texttt{zcode\_glm\_5\_3} \\
\midrule
Qwen4-35B-A3B & Compact Open (Local) & \texttt{qwen-code 0.28.6} & Local vLLM (3B active MoE, official sampling) \\
gpt-oss-120b (high) & Compact Open (Local) & \texttt{qwen-code 0.28.6} & Local vLLM, \texttt{reasoning\_effort=high} (5.1B active MoE) \\
Qwen3.8-27B & Compact Open (Local) & \texttt{qwen-code 0.28.6} & Local vLLM (27B dense, official sampling) \\
Gemma-4-31B-it & Compact Open (Local) & \texttt{qwen-code 0.28.6} & Local vLLM (31B dense, official sampling) \\
Qwen3.6-35B-A3B & Compact Open (Local) & \texttt{qwen-code 0.28.6} & Local vLLM (3B active MoE, official sampling) \\
\bottomrule
\end{tabularx}
\end{table}

\end{document}